\pdfoutput=1

\documentclass[11pt]{article}

\usepackage[final]{acl}

\usepackage{times}
\usepackage{latexsym}
\usepackage[T1]{fontenc}
\usepackage[utf8]{inputenc}
\usepackage{microtype}
\usepackage{inconsolata}
\usepackage{graphicx}
\AtBeginDocument{\DeclareFontShape{T1}{ptm}{m}{scit}{<->ssub*ptm/m/sc}{}}

\usepackage{booktabs}
\usepackage{multirow}
\usepackage{array}
\usepackage{makecell}
\usepackage[table]{xcolor}
\usepackage{amsmath}
\usepackage{subcaption}
\usepackage{placeins}
\usepackage{enumitem}
\usepackage{etoc}
\makeatletter
\renewcommand\@tocrmarg{2.55em plus 1fil}
\makeatother

\newcommand{\method}{\textsc{DecisionScore}}
\newcommand{\methodtwob}{\textsc{DecisionScore}-FT}
\newcommand{\methodzs}{\textsc{DecisionScore}-ZS}
\newcommand{\newsllm}{NewsLLM}

\graphicspath{{figures/pdf/}}

\providecommand{\blk}[1]{\textit{\textcolor{black!70}{#1}}}

\definecolor{dropred}{HTML}{B3352B}
\definecolor{upgreen}{HTML}{2E7D32}
\providecommand{\ci}[1]{{\tiny\textcolor{cigrey}{$\pm$#1}}}
\definecolor{cigrey}{HTML}{5C5C5C}
\definecolor{ourrow}{HTML}{E8F0F9}
\providecommand{\best}[1]{\textbf{#1}}
\providecommand{\second}[1]{\underline{#1}}

\usepackage{pgfplots}
\pgfplotsset{compat=1.18}
\usetikzlibrary{arrows.meta, calc, patterns, shapes.geometric, decorations.pathmorphing}
\usepackage{fontawesome5}
\usepgfplotslibrary{groupplots}
\definecolor{blueser}{HTML}{2A78D6}
\definecolor{orangeser}{HTML}{EB6834}

\newcommand{\promptbox}[1]{\par\smallskip\noindent\fbox{\parbox{\dimexpr\columnwidth-2\fboxsep-2\fboxrule\relax}{\raggedright\scriptsize\ttfamily #1}}\par\smallskip}
\newcommand{\slot}[1]{{\normalfont\itshape [#1]}}

\title{\method{}: Exploring Decision Models for Summarization Evaluation}

\author{%
Haohan Yuan$^{1}$ \quad Xi Niu$^{1}$ \quad Zhen Tan$^{2}$ \quad Depeng Xu$^{1}$ \quad Haopeng Zhang$^{1}$\thanks{Corresponding author.} \\[2pt]
$^{1}$University of North Carolina at Charlotte \quad $^{2}$Stevens Institute of Technology}

\DeclareRobustCommand{\decisionscorereleasenote}{%
  \footnotetext[2]{\hypertarget{decisionscore-release}{}%
    \href{https://github.com/HaohanYuan01/DecisionScore}{https://github.com/HaohanYuan01/DecisionScore}}%
}

\begin{document}
\makeatletter
\g@addto@macro\@thanks{\protect\decisionscorereleasenote}
\makeatother
\maketitle
\etocdepthtag.toc{mainmatter}

\begin{abstract}
Two widely used approaches to automatic summarization evaluation are pre-trained language model (PLM)-based evaluators and prompted large language model (LLM) judges.
The former are efficient but often limited in flexibility, while the latter are flexible but costly.
Recent decision models build on the language understanding and instruction-following capabilities of LLMs and are specifically post-trained for decision-making.
They directly return answer probabilities without autoregressive generation.
In this work, we introduce \textbf{Decision-as-a-Judge}, a new paradigm for summarization evaluation.
Our framework, \textbf{\method{}}, explores decision models for faithfulness and coverage evaluation in zero-shot and fine-tuned settings.
\methodzs{} outperforms all baselines in overall faithfulness at an estimated API cost as low as 1/70 of G-Eval's.
\methodtwob{} provides a unified 2B local evaluator that requires only one forward pass per summary-level judgment and outperforms all local baselines in overall faithfulness and on both coverage benchmarks.
On an independent benchmark featuring LLM-generated summaries, \methodtwob{} achieves the strongest agreement with human faithfulness judgments among the evaluated methods.
Our analysis further examines the roles of the underlying model and scoring mechanism, revealing how decision probabilities capture quality differences missed by generated ratings.
We have released our code and fine-tuned model.\textsuperscript{\hyperlink{decisionscore-release}{\textdagger}}
\end{abstract}

\definecolor{zsblue}{HTML}{3878D8}
\definecolor{ftteal}{HTML}{108870}
\definecolor{navy}{HTML}{282860}
\definecolor{labgrey}{HTML}{55555F}
\definecolor{coral}{HTML}{E76F51}
\definecolor{slate}{HTML}{8D99A6}
\newcommand{\cf}{\fontfamily{ComicNeue-TLF}\selectfont}
\newcommand{\labsize}{\fontsize{7}{8}\selectfont}
\newcommand{\titlesize}{\fontsize{7.4}{9}\selectfont}%
\newcommand{\axsize}{\fontsize{7.5}{9}\selectfont}

\newcommand{\panelA}[1]{\begin{scope}[x=0.42cm, y=4.4cm]#1\end{scope}}
\newcommand{\panelB}[1]{\begin{scope}[xshift=3.84cm, x=0.45cm, y=4.4cm]#1\end{scope}}

\newcommand{\pointsA}{%
  \node[zsmk] (p1) at (6.0,0.88) {};
  \node[zsmk] (p2) at (4.8,0.70) {};
  \node[judgemk] at (2.5,0.51) {};
  \node[judgemk] at (1.1,0.32) {};
  \node[tlabzs, anchor=east] at ($(p1)-(0.62,0)$) {DS-ZS (d1-ultra)};
  \node[tlabzs, anchor=east] at ($(p2)-(0.62,0)$) {DS-ZS (JEV)};
  \node[tlab, anchor=west] at (3.05,0.51) {G-Eval};
  \node[tlab, anchor=west] at (1.65,0.32) {FineSurE};
}
\newcommand{\pointsB}{%
  \node[ftmk] (q1) at (6.2,0.86) {};
  \node[localmk] at (5.2,0.56) {};
  \node[localmk] at (4.2,0.50) {};
  \node[localmk] at (3.2,0.66) {};
  \node[localmk] at (2.3,0.42) {};
  \node[localmk] at (0.8,0.30) {};
  \node[tlabft, anchor=east] at ($(q1)-(0.62,0)$) {DS-FT};
  \node[tlab, anchor=south] at (5.2,0.595) {AlignScore};
  \node[tlab, anchor=east] at (3.9,0.50) {SummaC};
  \node[tlab, anchor=south] at (3.2,0.695) {MiniCheck};
  \node[tlab, anchor=north] at (2.3,0.385) {UniEval};
  \node[tlab, anchor=north west] at (0.25,0.262) {QuestEval};
}

\newcommand{\card}[6]{%
  \draw[#1, line width=1.1pt, rounded corners=6pt, fill=#2, #6] (-1.0,0.02) rectangle (7.35,1.2);
  \node[font=\cf\titlesize\bfseries, text=navy, anchor=west] at (-0.72,1.115) {\textcolor{#1}{#3}\,#4};
  \node[font=\cf\axsize, text=labgrey, anchor=north] at (3.5,0.135) {#5};
  \node[font=\cf\axsize, text=labgrey, rotate=90, anchor=south] at (-0.12,0.575) {Performance};
}

\pgfmathsetseed{11}
\tikzset{
  tlab/.style={font=\cf\labsize, text=labgrey, inner sep=1pt},
  tlabzs/.style={font=\cf\labsize\bfseries, text=zsblue, inner sep=1pt},
  tlabft/.style={font=\cf\labsize\bfseries, text=ftteal, inner sep=1pt},
  sketch/.style={
    decorate,
    decoration={random steps, segment length=10pt, amplitude=0.25pt}
  },
  zsmk/.style={
    star, star points=5, star point ratio=2.3,
    minimum size=13pt, inner sep=0pt,
    fill=zsblue, draw=navy, line width=0.65pt, line join=round
  },
  ftmk/.style={zsmk, fill=ftteal},
  judgemk/.style={
    regular polygon, regular polygon sides=3,
    minimum size=9.5pt, inner sep=0pt,
    fill=coral!85, draw=navy!80, line width=0.5pt, line join=round
  },
  localmk/.style={
    circle, minimum size=6.8pt, inner sep=0pt,
    fill=slate!40, draw=navy!80, line width=0.5pt
  }
}
\newcommand{\axes}{%
  \draw[navy, line width=0.75pt, line cap=round, sketch]
    (0,0.15) -- (6.95,0.15);
  \draw[navy, line width=0.75pt, -{Stealth[length=4pt, round]}]
    (6.9,0.15) -- (7.1,0.15);
  \draw[navy, line width=0.75pt, line cap=round, sketch]
    (0,0.15) -- (0,1.0);
  \draw[navy, line width=0.75pt, -{Stealth[length=4pt, round]}]
    (0,0.99) -- (0,1.03);
}

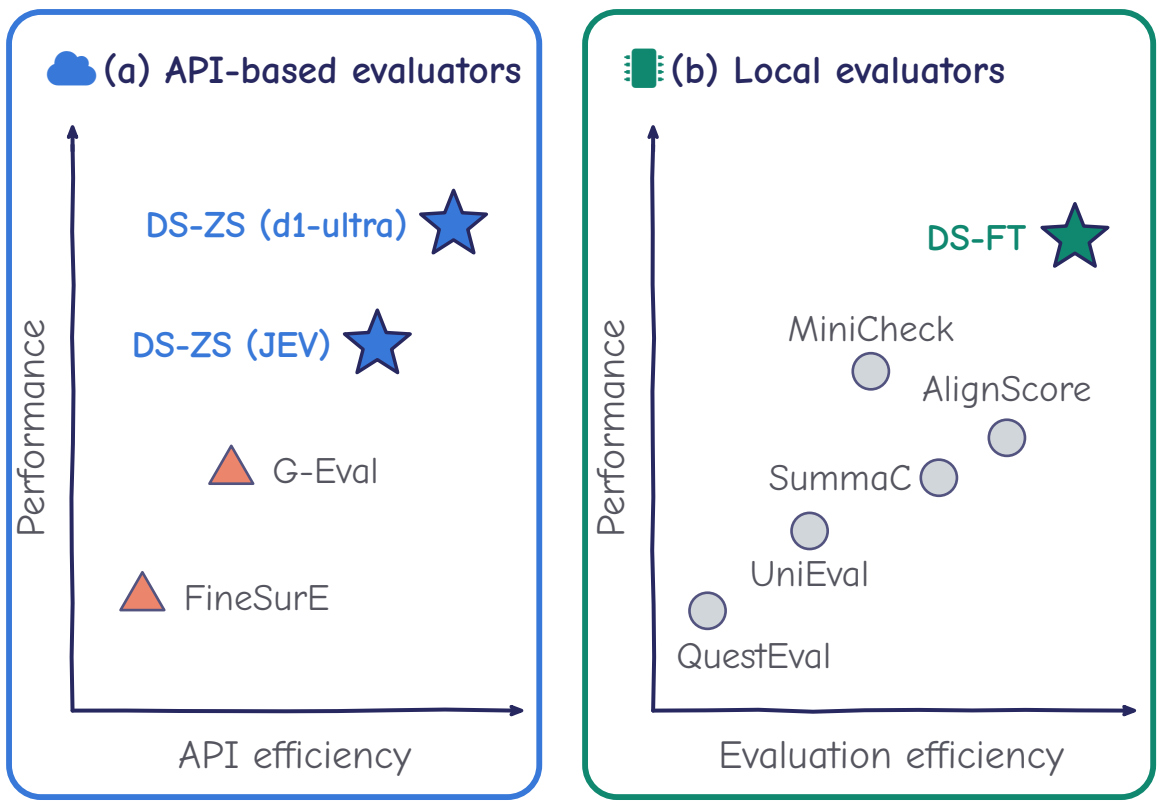
\begin{figure}[t]
\centering
\begin{tikzpicture}
  \panelA{\card{zsblue}{white}{\faCloud}{(a) API-based evaluators}{API efficiency}{}\axes\pointsA}
  \panelB{\card{ftteal}{white}{\faMicrochip}{(b) Local evaluators}{Evaluation efficiency}{}\axes\pointsB}
\end{tikzpicture}
\caption{Illustration of faithfulness performance and efficiency for API-based (a) and local (b) evaluators. DS-ZS and DS-FT denote our zero-shot and fine-tuned evaluators, respectively.}
\label{fig:teaser}
\end{figure}

\section{Introduction}
\label{sec:intro}

Summarization has become an essential tool for managing information~\citep{zhang-etal-2024-benchmarking}.
People rely on summaries to keep up with growing volumes of documents, meetings, and messages~\citep{zhong-etal-2021-qmsum}, while language-model agents use them to compress long contexts for subsequent tasks~\citep{packer2023memgpt}.
In both cases, unsupported claims can lead to incorrect decisions, while missing important information can leave readers or agents with an incomplete understanding of the source.
Faithfulness and coverage are therefore two important dimensions of summary quality~\citep{fabbri-etal-2021-summeval}.
Human evaluation is slow and costly, while lexical overlap metrics such as ROUGE~\citep{lin-2004-rouge} provide only indirect measures of quality.

Current model-based approaches to summarization evaluation commonly rely on pre-trained language model (PLM)-based evaluators or prompted LLM judges.
PLM-based evaluators such as SummaC~\citep{laban-etal-2022-summac}, AlignScore~\citep{zha-etal-2023-alignscore}, MiniCheck~\citep{tang-etal-2024-minicheck}, and UniEval~\citep{zhong-etal-2022-towards} are inexpensive to run, but many rely on sentence-level judgments and offer limited support for coverage evaluation without reference summaries.
Prompted LLM judges such as G-Eval~\citep{liu-etal-2023-g} and FineSurE~\citep{song-etal-2024-finesure} offer greater flexibility through natural language instructions, but generating evaluation scores or explanations incurs additional inference costs.
Moreover, LLM judges can struggle to distinguish summarization systems of similar quality~\citep{shen-etal-2023-large}.

Recent advances in decision models, such as d1~\citep{liquidAI2026d12b,liquidAI2026d1ultra} and JEV~\citep{typesafe2026jev}, offer a new opportunity for summarization evaluation.
These models build on the language understanding and instruction-following capabilities of LLMs and are specifically post-trained for decision-making.
They directly return answer probabilities in a single forward pass without autoregressive generation.
These characteristics make decision models particularly promising for evaluation tasks that primarily require quality scores rather than generated explanations.

In this work, we introduce \textbf{Decision-as-a-Judge}, a new paradigm for summarization evaluation, and propose \textbf{\method{}} to explore decision models in two settings.
Through \textbf{\methodzs{}} (DS-ZS), we investigate the zero-shot capabilities of d1-ultra and JEV~1.13 for whole-summary faithfulness and importance-weighted sentence-level coverage.
We further explore their trainability by jointly fine-tuning d1-2B, resulting in \textbf{\methodtwob{}} (DS-FT), a unified local evaluator that directly assesses both dimensions at the summary level without reference summaries.

As illustrated in Figure~\ref{fig:teaser}, decision models achieve strong evaluation performance with high efficiency.
Across seven faithfulness benchmarks, DS-ZS with d1-ultra and JEV~1.13 achieves overall scores of 0.888 and 0.871, respectively, compared with 0.815 for the strongest baseline, at approximately 1/70 and 1/50 of G-Eval's estimated API cost.
DS-FT outperforms all local baselines in overall faithfulness and on both coverage benchmarks, while requiring only one forward pass per summary-level judgment.
Notably, on an additional collection of 3,649 summaries generated by 19 systems, including 16 LLMs~\citep{zhang-etal-2024-benchmarking}, DS-FT achieves the strongest agreement with human faithfulness judgments among the evaluated methods.

Our analysis shows that both the underlying model and scoring mechanism matter for evaluation.
Decision probabilities help distinguish summaries of different quality that receive identical scores from generative judges, accounting for approximately 85\% of DS-FT's improvement over G-Eval.
Widening G-Eval's scoring range does not significantly improve ranking accuracy.
Our main contributions include:
(1) We introduce \textbf{Decision-as-a-Judge}, a new paradigm for summarization evaluation.
(2) We explore decision models in zero-shot and fine-tuned settings, demonstrating their effectiveness and efficiency across nine benchmarks.
(3) We investigate how decision models distinguish summaries of different quality and how their evaluation capabilities vary across scoring methods and levels of granularity.

\begin{figure*}[t]
\centering
\includegraphics[width=\textwidth]{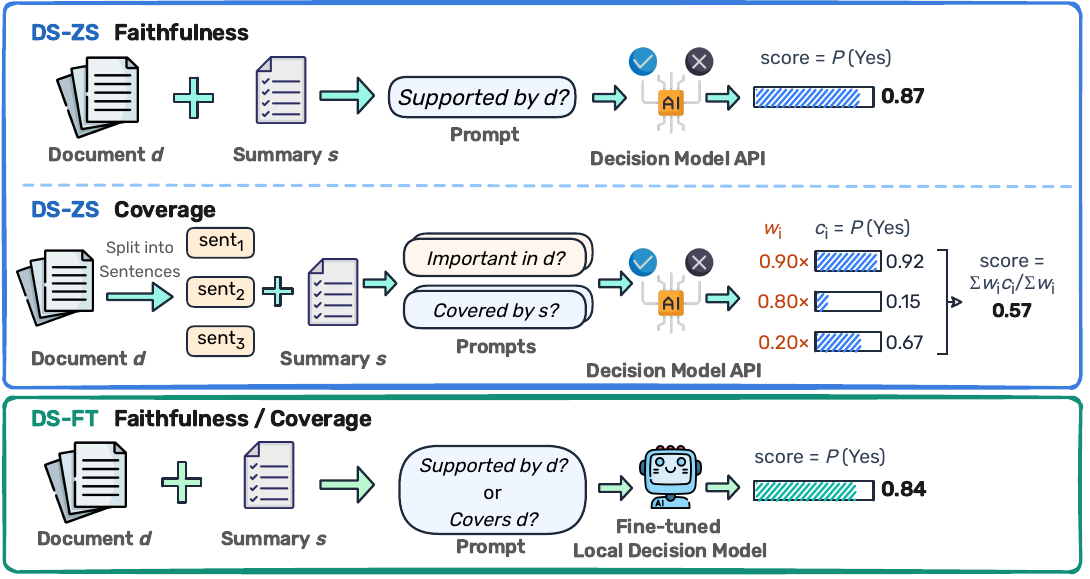}
\caption{Overview of \method{}. DS-ZS evaluates faithfulness directly and coverage through importance-weighted sentence-level judgments, while DS-FT directly evaluates both dimensions.}
\label{fig:method}
\end{figure*}

\section{Related Work}
\label{sec:related}

\paragraph{Summarization Evaluation.}
Traditional metrics such as ROUGE~\citep{lin-2004-rouge} and BERTScore~\citep{zhang2020bertscore} measure lexical overlap and semantic similarity with references.
The Pyramid Method~\citep{nenkova-passonneau-2004-evaluating} evaluates content selection using semantic content units, while SummEval~\citep{fabbri-etal-2021-summeval} considers consistency, relevance, coherence, and fluency.
We focus on faithfulness and coverage, both related to information preservation.

\paragraph{PLM-based Evaluators.}
Existing evaluators primarily assess faithfulness through natural language inference \citep[SummaC;][]{laban-etal-2022-summac}, information alignment \citep[AlignScore;][]{zha-etal-2023-alignscore}, and claim verification \citep[MiniCheck;][]{tang-etal-2024-minicheck}.
QuestEval~\citep{scialom-etal-2021-questeval} uses question answering, while BARTScore~\citep{yuan2021bartscoreevaluatinggeneratedtext} uses generation likelihoods.
UniEval~\citep{zhong-etal-2022-towards} formulates multiple evaluation dimensions as Boolean questions and uses Yes/No probabilities as scores, but evaluates consistency sentence by sentence and requires references for relevance.

\paragraph{LLMs as Judges.}
G-Eval~\citep{liu-etal-2023-g} prompts LLMs with evaluation criteria and weights numerical ratings by their probabilities.
Fine-grained approaches evaluate sentences and key facts~\citep{song-etal-2024-finesure}, atomic facts~\citep{min-etal-2023-factscore}, or checklists~\citep{lee2025checkevalreliablellmasajudgeframework}.
Other studies use generation likelihoods~\citep{fu2023gptscoreevaluatedesire} or answer correctness probabilities~\citep{kadavath2022languagemodelsmostlyknow} for evaluation.

\paragraph{Decision Models.}
Recent work develops language models specifically for decision-making~\citep{liquidAI2026d12b,liquidAI2026d1ultra,typesafe2026jev}.
Related studies explore decision models for confidence-based routing~\citep{li2026jevasajudgeacceptconfidentescalate} and rubric-based evaluation~\citep{rao2026decisionmodelsvsllms}.
Our work focuses on graded summarization evaluation, investigating how decision models capture differences in summary quality and how they can be fine-tuned into unified evaluators.

\section{\method{}}
\label{sec:method}

\method{} employs decision models as summarization evaluators in two settings: zero-shot evaluation (\methodzs{}) and evaluation with a decision model jointly fine-tuned for faithfulness and coverage (\methodtwob{}).
Figure~\ref{fig:method} provides an overview of our framework.

\subsection{Decision-as-a-Judge}
\label{sec:method:readout}

A decision model takes an input containing task-relevant information and a natural language prompt specifying the decision.
Unlike generative LLMs, it directly returns answer probabilities without autoregressive text generation.
In this work, we use the binary decision output, which returns probabilities for Yes and No in a single forward pass.

For summarization evaluation, we provide the decision model with a source document $d$, a candidate summary $s$, and a natural language prompt $p$ specifying the evaluation criterion.
We use the model's positive decision probability as a graded quality score:
\begin{equation}
\mathrm{DS}(d,s,p)=P_\theta(y=1\mid d,s,p),
\label{eq:ds}
\end{equation}
where $\theta$ denotes the decision model parameters and $y\in\{0,1\}$ corresponds to No and Yes, respectively.
We refer to the positive decision probability as $P(\mathrm{Yes})$ throughout the paper.
Our goal is to align evaluation scores with human judgments of summary quality rather than to estimate a literal proportion of supported or covered information.
We examine this alignment empirically and investigate whether it can be improved through fine-tuning on graded human ratings (Section~\ref{sec:method:training}).

\method{} is reference-free, requiring no reference summaries, and evaluates each candidate summary independently.
By changing the evaluation prompt and the information provided to the model, we can assess different quality dimensions at different levels of granularity.

\subsection{Scoring Faithfulness and Coverage}
\label{sec:method:questions}

\paragraph{Faithfulness.}
Faithfulness measures the extent to which the factual claims in a summary are supported by the source document.
Both \methodzs{} and \methodtwob{} directly evaluate whole summaries using $\mathrm{DS}(d,s,p_f)$, where $p_f$ asks the model to assess the overall degree of factual support.
The same approach can also evaluate individual sentences or claims by changing the evaluation input and, when appropriate, the prompt.

\paragraph{Coverage.}
Coverage measures how much important information from the source document is preserved in the summary.
Unlike faithfulness, coverage requires identifying important information in the source and determining whether it is preserved in the summary.

For \methodzs{}, we split the source document $d$ into sentences $\mathrm{sent}_1,\ldots,\mathrm{sent}_m$ using a rule-based splitter.
We first use the decision model to assess the importance of each sentence given the full document, $w_i=P_\theta(y=1\mid d,\mathrm{sent}_i,p_w)$, where $p_w$ asks whether the sentence contains important information that a summary should include.
We then use a coverage prompt $p_c$ to assess whether the information in each sentence is stated in or entailed by the candidate summary, $c_i=P_\theta(y=1\mid s,\mathrm{sent}_i,p_c)$.
The final coverage score is the importance-weighted average of these probabilities:
\begin{equation}
\mathrm{Cov}_{\mathrm{ZS}}(d,s)
=\frac{\sum_{i=1}^{m} w_i\,c_i}{\sum_{i=1}^{m} w_i}.
\label{eq:cov}
\end{equation}
The importance scores are computed once per source document and shared across its candidate summaries.
Both importance and coverage judgments are made by the decision model, without requiring a generative model at inference time.

\methodtwob{} instead evaluates coverage directly at the summary level, using $\mathrm{Cov}_{\mathrm{FT}}(d,s)=\mathrm{DS}(d,s,p'_c)$, where $p'_c$ asks how much important information from the source is preserved in the summary.
Sentence-level evaluation benefits d1-ultra and JEV~1.13, whereas d1-2B performs better at the summary level (Section~\ref{sec:analysis:granularity}).
When specific pieces of information to be covered are provided, as in SummHay~\citep{laban-etal-2024-summary}, both variants directly evaluate the coverage of each target insight.
Appendix~\ref{app:prompts} provides the evaluation prompts, and Appendix~\ref{app:robust} examines their robustness to paraphrasing.

\subsection{Fine-Tuning a Decision Model}
\label{sec:method:training}

\paragraph{Training objective.}
To explore whether a single decision model can learn different evaluation criteria, we jointly fine-tune it for faithfulness and coverage evaluation.
To adapt its probability outputs to graded quality assessment, we use human ratings as soft targets after rescaling them to $[0,1]$, alongside binary factual-support labels.
Given an evaluation input $x$, such as a source document with a summary or a summary sentence, a prompt $p$, a target score $h\in[0,1]$, and a predicted probability $\hat{y}=P_\theta(y=1\mid x,p)$, we minimize binary cross-entropy:
\begin{equation}
\mathcal{L}
=-[h\log\hat{y}+(1-h)\log(1-\hat{y})].
\label{eq:loss}
\end{equation}

\paragraph{Training data.}
Our training set comprises 4,091 examples, including summary-level expert faithfulness ratings, sentence-level factual-support labels, and whole-summary coverage scores from REALSumm~\citep{bhandari-etal-2020-evaluating}.
To address the imbalance in sentence-level supervision, we complement human-annotated unsupported sentences with supported sentences constructed from the corresponding source documents.
During training, we balance faithfulness and coverage in each batch and sample summary-level and sentence-level faithfulness examples in approximately equal proportions.
Appendix~\ref{app:traindata} details the training data construction.

At inference time, the same fine-tuned model evaluates either dimension by changing the evaluation prompt, requiring only one forward pass per summary-level judgment.

\begin{table*}[t]
\caption{Faithfulness evaluation on four training and three transfer benchmarks. On FRANK and TofuEval, AUROC is computed on sentences and PairAcc on summaries. Transfer averages the five transfer metrics; Overall averages all ten, with 95\% confidence interval half-widths.}
\label{tab:faith}
\centering
\footnotesize
\setlength{\tabcolsep}{1.5pt}
\renewcommand{\arraystretch}{0.95}
\resizebox{\textwidth}{!}{%
\begin{tabular}{@{}l ccccc ccccc cc@{}}
\toprule
& \multicolumn{5}{c}{Training benchmarks} & \multicolumn{5}{c}{Transfer benchmarks} & \multicolumn{2}{c}{Aggregate} \\
\cmidrule(lr){2-6}\cmidrule(lr){7-11}\cmidrule(lr){12-13}
& \multicolumn{2}{c}{SummEval} & XSumFaith & QAGS & CoGenSumm & \multicolumn{2}{c}{FRANK} & FactCC & \multicolumn{2}{c}{TofuEval} & & \\
\cmidrule(lr){2-3}\cmidrule(lr){7-8}\cmidrule(lr){10-11}
Evaluator & AUROC & PairAcc & AUROC & AUROC & AUROC & AUROC & PairAcc & AUROC & AUROC & PairAcc & Transfer & Overall \\
\midrule
\multicolumn{13}{c}{\blk{(a) PLM-based evaluators}} \\
SummaC~\citeyearpar{laban-etal-2022-summac} & 0.781 & 0.799 & 0.451 & 0.798 & 0.669 & 0.826 & 0.798 & 0.923 & 0.596 & 0.569 & 0.743 & 0.721\ci{0.040} \\
AlignScore~\citeyearpar{zha-etal-2023-alignscore} & 0.636 & 0.711 & 0.580 & 0.811 & 0.769 & 0.810 & 0.803 & 0.887 & 0.789 & 0.676 & 0.793 & 0.747\ci{0.037} \\
MiniCheck~\citeyearpar{tang-etal-2024-minicheck} & 0.842 & 0.813 & \second{0.849} & 0.772 & 0.513 & 0.791 & 0.821 & 0.846 & 0.831 & 0.687 & 0.795 & 0.777\ci{0.036} \\
UniEval~\citeyearpar{zhong-etal-2022-towards} & \second{0.886} & 0.905 & 0.533 & 0.590 & 0.781 & 0.780 & 0.763 & 0.805 & 0.515 & 0.557 & 0.684 & 0.712\ci{0.039} \\
\midrule
\multicolumn{13}{c}{\blk{(b) QA-based evaluators}} \\
QuestEval~\citeyearpar{scialom-etal-2021-questeval} & 0.764 & 0.763 & 0.447 & 0.622 & 0.688 & 0.761 & 0.710 & 0.767 & 0.628 & 0.572 & 0.688 & 0.672\ci{0.045} \\
\midrule
\multicolumn{13}{c}{\blk{(c) Prompt-based LLM judges}} \\
G-Eval~\citeyearpar{liu-etal-2023-g} & 0.813 & 0.839 & 0.792 & 0.829 & 0.781 & 0.779 & 0.834 & 0.926 & 0.811 & 0.746 & 0.819 & 0.815\ci{0.035} \\
FineSurE~\citeyearpar{song-etal-2024-finesure} & 0.834 & 0.855 & 0.583 & 0.845 & \second{0.799} & 0.805 & 0.809 & 0.927 & 0.774 & 0.716 & 0.806 & 0.795\ci{0.030} \\
\midrule
\multicolumn{13}{c}{\blk{(d) \method{} (ours)}} \\
\rowcolor{ourrow} DS-ZS (d1-ultra) & 0.869 & \best{0.947} & \best{0.938} & 0.878 & \best{0.850} & \best{0.881} & \best{0.894} & \best{0.981} & \best{0.878} & \second{0.764} & \best{0.880} & \best{0.888}\ci{0.023} \\
\rowcolor{ourrow} DS-ZS (JEV 1.13) & \best{0.895} & \second{0.937} & 0.823 & \second{0.908} & 0.775 & 0.870 & \second{0.883} & \second{0.970} & \second{0.872} & \best{0.774} & \second{0.874} & \second{0.871}\ci{0.030} \\
\rowcolor{ourrow} DS-FT (d1-2B) & 0.869 & 0.921 & 0.788 & \best{0.928} & 0.728 & \second{0.874} & 0.881 & 0.953 & 0.808 & 0.746 & 0.853 & 0.850\ci{0.029} \\
\bottomrule
\end{tabular}}
\end{table*}

\section{Experimental Setup}
\label{sec:setup}

\subsection{Benchmarks}
We evaluate \method{} on nine benchmarks comprising over 9,600 annotated evaluation units, including summaries, sentences, claims, and insights.
Five benchmarks provide supervision for fine-tuning \methodtwob{}, which we refer to as training benchmarks, and four transfer benchmarks assess cross-benchmark generalization across domains and evaluation granularities.
We further evaluate agreement with human faithfulness judgments on 3,649 news summaries from 19 systems, including 16 LLMs, released by \citet{zhang-etal-2024-benchmarking}, which we refer to as \newsllm{}.

For faithfulness, SummEval~\citep{fabbri-etal-2021-summeval} provides graded expert consistency ratings, while XSumFaith~\citep{maynez-etal-2020-faithfulness}, QAGS~\citep{wang-etal-2020-asking}, and CoGenSumm~\citep{falke-etal-2019-ranking} provide binary factuality labels.
For coverage, REALSumm~\citep{bhandari-etal-2020-evaluating} measures the proportion of human-annotated content units preserved in a summary.
For fine-tuned evaluation, we split these five benchmarks by source document into training, validation, and test sets, and evaluate all methods on the same test sets.

As transfer benchmarks, we further evaluate on FRANK~\citep{pagnoni-etal-2021-understanding} and FactCC~\citep{kryscinski-etal-2020-evaluating} for factuality evaluation, TofuEval~\citep{tang-etal-2024-tofueval} for dialogue summarization, and SummHay~\citep{laban-etal-2024-summary} for insight-level coverage.
These four benchmarks are not used for fine-tuning or checkpoint selection.
When sentence-level or claim-level labels are available, we evaluate the corresponding text directly.
On SummHay, we evaluate the provided target insights.
Appendix~\ref{app:data} provides benchmark statistics and data splits.

\subsection{Evaluation Metrics}
\label{sec:setup:metrics}
We assess automatic evaluators by measuring their agreement with human judgments.
For faithfulness, the area under the receiver operating characteristic curve (AUROC) measures how well scores distinguish supported from unsupported texts on all seven benchmarks.
On SummEval, a perfect expert consistency rating defines the positive class.
SummEval, FRANK, and TofuEval also provide graded or summary-level judgments, for which pairwise accuracy (PairAcc) measures how often an evaluator correctly orders two summaries with different human ratings, with half credit for ties.
On SummEval and FRANK, we average PairAcc over pairs within each article and then over articles; on TofuEval, we compare summaries within dialogue topics.
Transfer averages the five faithfulness metrics on transfer benchmarks, while Overall averages all ten faithfulness metrics.
For additional model comparisons, we also report mean AUROC on the test sets of the four faithfulness training benchmarks (SummEval, XSumFaith, QAGS, and CoGenSumm).

For coverage, we report both PairAcc and Spearman correlation within each REALSumm article and among the insights of each SummHay summary, averaging the resulting scores across evaluation groups.
PairAcc measures whether evaluators correctly order items with different reference labels, while Spearman correlation measures overall rank agreement, including reference ties.

We estimate 95\% confidence intervals for faithfulness and coverage metrics using bootstrap resampling~\citep{deutsch-etal-2021-statistical} and compare evaluators using a paired bootstrap.
Appendices~\ref{app:protocols} and~\ref{app:ci} provide further details on aggregation and statistical testing.

\subsection{Baselines}
We compare \method{} with seven representative evaluation methods.
For PLM-based evaluators, we use SummaC-Conv~\citep{laban-etal-2022-summac}, AlignScore-base~\citep{zha-etal-2023-alignscore}, MiniCheck~\citep{tang-etal-2024-minicheck} with Flan-T5-Large, and UniEval~\citep{zhong-etal-2022-towards}.
We use UniEval's sentence-averaged consistency score and exclude its reference-based relevance score from the REALSumm comparison.
For question answering (QA)-based evaluators, we use QuestEval~\citep{scialom-etal-2021-questeval} with its precision score for faithfulness and recall score for coverage on the training benchmarks, and its default score on the transfer benchmarks.

For prompt-based LLM judges, we use G-Eval~\citep{liu-etal-2023-g} and FineSurE~\citep{song-etal-2024-finesure}, both with GPT-5.6-terra.
We follow their respective evaluation criteria and prompts (Appendix~\ref{app:baseline_prompts}), with FineSurE extracting its own key facts.
Metrics use examples with usable scores; Appendices~\ref{app:protocols} and~\ref{app:failures} report the full backbone specifications and scoring failures.

\subsection{Implementation Details}
For \methodzs{}, we use d1-ultra and JEV~1.13 via API.
Source documents are split at sentence-final punctuation, with fragments of fewer than three content words removed.
For \methodtwob{}, we use d1-2B, a 1.92B-parameter decision model derived from LFM3-VL-2B through decision-oriented post-training~\citep{liquidai2026lfm3}.
We jointly fine-tune d1-2B for faithfulness and coverage using low-rank adaptation (LoRA;~\citealp{hu2022lora}), with rank 16, a learning rate of $2\times10^{-5}$, and an effective batch size of 18.
We train for 2,000 steps and select the checkpoint based on Spearman correlation on the REALSumm validation set (Appendix~\ref{app:training}).

For all hosted models, we estimate API costs per 1,000 summaries using token consumption derived from our logged evaluation requests and the corresponding input and output token prices on OpenRouter~\citep{openrouter2026pricing}.
For local evaluators, we measure the time required for the full evaluation procedure, including preprocessing and score aggregation where applicable, on a single NVIDIA H200 NVL GPU using each evaluator's fastest tested batch size, with the median of three timed passes after warm-up.
Appendix~\ref{app:efficiency} provides further details.

\section{Results}
\label{sec:results}

\subsection{Faithfulness Evaluation}
\label{sec:results:main}

Table~\ref{tab:faith} reports faithfulness evaluation results across seven benchmarks.
\methodzs{} with d1-ultra and JEV~1.13 achieves overall scores of 0.888 and 0.871, respectively, outperforming all baselines ($p<0.001$).
\methodtwob{} achieves an overall score of 0.850, also outperforming all baselines ($p\leq0.019$).
Fine-tuning improves the overall faithfulness score of d1-2B from 0.811 to 0.850 ($p<0.01$; Appendix~\ref{app:design}).
\methodtwob{} also achieves a Transfer score of 0.853, outperforming all seven baselines on this aggregate metric ($p<0.001$).
\begin{table}[t]
\caption{Coverage evaluation on REALSumm and SummHay. $\rho$ denotes within-group Spearman correlation. PairAcc is reported with 95\% confidence interval half-widths.}
\label{tab:coverage}
\centering
\footnotesize
\setlength{\tabcolsep}{3pt}
\renewcommand{\arraystretch}{0.95}
\begin{tabular*}{\columnwidth}{@{\extracolsep{\fill}}l cccc@{}}
\toprule
& \multicolumn{2}{c}{REALSumm} & \multicolumn{2}{c}{SummHay} \\
\cmidrule(lr){2-3}\cmidrule(lr){4-5}
Evaluator & PairAcc & $\rho$ & PairAcc & $\rho$ \\
\midrule
\multicolumn{5}{c}{\blk{(a) PLM-based evaluators}} \\
SummaC & 0.534\ci{0.055} & 0.095 & 0.699\ci{0.031} & 0.363 \\
AlignScore & 0.569\ci{0.048} & 0.182 & 0.738\ci{0.033} & 0.425 \\
MiniCheck & 0.467\ci{0.060} & $-$0.079 & 0.779\ci{0.032} & 0.496 \\
UniEval & -- & -- & 0.664\ci{0.036} & 0.288 \\
\midrule
\multicolumn{5}{c}{\blk{(b) QA-based evaluators}} \\
QuestEval & 0.548\ci{0.025} & 0.123 & 0.774\ci{0.025} & 0.497 \\
\midrule
\multicolumn{5}{c}{\blk{(c) Prompt-based LLM judges}} \\
G-Eval & 0.555\ci{0.055} & 0.169 & 0.840\ci{0.024} & \best{0.671} \\
FineSurE & 0.612\ci{0.053} & 0.303 & 0.710\ci{0.025} & 0.482 \\
\midrule
\multicolumn{5}{c}{\blk{(d) \method{} (ours)}} \\
\rowcolor{ourrow} DS-ZS (d1-ultra) & \second{0.624}\ci{0.058} & \second{0.320} & \second{0.851}\ci{0.025} & 0.620 \\
\rowcolor{ourrow} DS-ZS (JEV 1.13) & 0.605\ci{0.070} & 0.281 & \best{0.868}\ci{0.026} & \second{0.643} \\
\rowcolor{ourrow} DS-FT (d1-2B) & \best{0.632}\ci{0.077} & \best{0.349} & 0.828\ci{0.030} & 0.579 \\
\bottomrule
\end{tabular*}
\end{table}

Both zero-shot decision models achieve higher SummEval PairAcc (0.947 for d1-ultra and 0.937 for JEV~1.13) than the strongest PLM-based evaluator, UniEval (0.905), and the strongest prompted judge, FineSurE (0.855).
Their advantages extend across benchmarks and evaluation granularities: together, they achieve the highest score on every metric except QAGS AUROC, including sentence-level evaluation on FRANK (0.881) and claim-level evaluation on FactCC (0.981).

\methodtwob{} also outperforms all PLM-based evaluators in SummEval PairAcc and achieves the lowest SummEval MAE (0.039; Appendix~\ref{app:mae}).
Its advantages extend to the three faithfulness transfer benchmarks.
On FRANK and FactCC, it achieves AUROCs of 0.874 and 0.953, respectively, higher than all PLM-based evaluators.
On TofuEval, it leads the PLM-based evaluators in summary-level ranking, while MiniCheck performs better at the sentence level.

\subsection{Coverage Evaluation}
\label{sec:results:coverage}

Most existing PLM-based evaluators are trained for faithfulness, with relatively few models specifically designed for reference-free coverage evaluation.
On REALSumm, these evaluators achieve a PairAcc of at most 0.569 (Table~\ref{tab:coverage}).
\methodzs{} achieves 0.624 with d1-ultra and 0.605 with JEV~1.13, comparable to FineSurE (0.612), without relying on generative models.
\methodtwob{} achieves the highest PairAcc (0.632) with a single judgment per summary, significantly outperforming all PLM-based evaluators and QuestEval ($p \le 0.029$).

SummHay instead evaluates whether a summary covers individual reference insights.
Although \methodtwob{} is trained only on whole-summary coverage scores, it achieves a PairAcc of 0.828, outperforming all local baselines ($p<0.001$).
The zero-shot models achieve 0.851 with d1-ultra and 0.868 with JEV~1.13, and JEV~1.13 outperforms G-Eval (0.840, $p=0.002$).
These results demonstrate that a single fine-tuned decision model can assess both faithfulness and coverage across different evaluation granularities.

\colorlet{costgrey}{black!55}
\colorlet{costnavy}{blueser!60!black}
\pgfplotsset{
  cb/.style 2 args={draw=#1, line width=0.5pt, fill=#1!14,
    postaction={pattern=#2, pattern color=#1!80}, bar shift=0pt},
  cbpanel/.style={
    scale only axis, width=0.33\columnwidth, height=1.75cm,%
    ybar, bar width=7pt,
    axis lines*=left, axis line style={black!35},
    ymajorgrids, grid style={black!25, dashed},
    yticklabel style={font=\tiny, text=black!60},
    ylabel style={font=\tiny, text=black!75, yshift=-3pt},
    xticklabel style={font=\tiny, text=black!75, rotate=40, anchor=north east, inner sep=1pt},
    major tick style={black!35}, xtick style={draw=none}, minor tick style={draw=none},
    title style={font=\scriptsize, yshift=-3pt},
    enlarge x limits=0.14,
    point meta=explicit symbolic,
    nodes near coords, every node near coord/.append style={font=\tiny, text=black!80, inner sep=1pt},
    clip=false,
  },
}

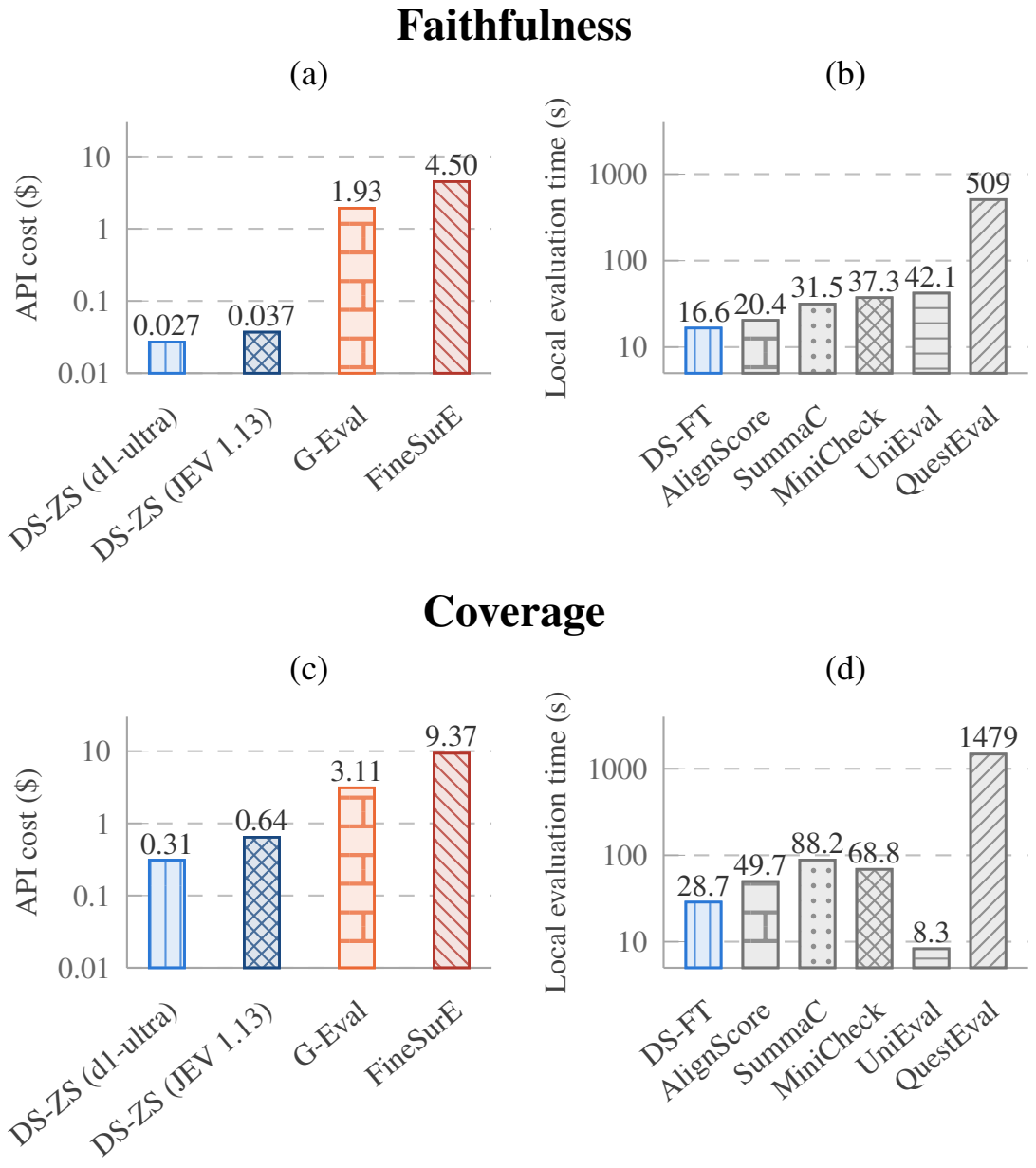
\begin{figure}[!t]
\centering
\begin{minipage}[t]{\columnwidth}\centering\small\textbf{Faithfulness}\par
\begin{tikzpicture}
\begin{groupplot}[group style={group size=2 by 1, horizontal sep=1.2cm}, ymode=log, log origin=infty]
\nextgroupplot[cbpanel, title={(a)}, ylabel={API cost (\$)},
  symbolic x coords={DS-ZS (d1-ultra), DS-ZS (JEV 1.13), G-Eval, FineSurE},
  xtick={DS-ZS (d1-ultra), DS-ZS (JEV 1.13), G-Eval, FineSurE},
  ymin=0.01, ymax=30, ytick={0.01,0.1,1,10}, yticklabels={0.01,0.1,1,10}]
\addplot[cb={blueser}{vertical lines}] coordinates {(DS-ZS (d1-ultra),0.027) [0.027]};
\addplot[cb={costnavy}{crosshatch}] coordinates {(DS-ZS (JEV 1.13),0.037) [0.037]};
\addplot[cb={orangeser}{bricks}] coordinates {(G-Eval,1.93) [1.93]};
\addplot[cb={dropred}{north west lines}] coordinates {(FineSurE,4.50) [4.50]};

\nextgroupplot[cbpanel, title={(b)}, ylabel={Local evaluation time (s)},
  symbolic x coords={DS-FT, AlignScore, SummaC, MiniCheck, UniEval, QuestEval},
  xtick={DS-FT, AlignScore, SummaC, MiniCheck, UniEval, QuestEval},
  ymin=5, ymax=4000, ytick={10,100,1000}, yticklabels={10,100,1000}]
\addplot[cb={blueser}{vertical lines}] coordinates {(DS-FT,16.6) [16.6]};
\addplot[cb={costgrey}{bricks}] coordinates {(AlignScore,20.4) [20.4]};
\addplot[cb={costgrey}{dots}] coordinates {(SummaC,31.5) [31.5]};
\addplot[cb={costgrey}{crosshatch}] coordinates {(MiniCheck,37.3) [37.3]};
\addplot[cb={costgrey}{horizontal lines}] coordinates {(UniEval,42.1) [42.1]};
\addplot[cb={costgrey}{north east lines}] coordinates {(QuestEval,509) [509]};
\end{groupplot}
\end{tikzpicture}
\end{minipage}\par\smallskip
\begin{minipage}[t]{\columnwidth}\centering\small\textbf{Coverage}\par
\begin{tikzpicture}
\begin{groupplot}[group style={group size=2 by 1, horizontal sep=1.2cm}, ymode=log, log origin=infty]
\nextgroupplot[cbpanel, title={(c)}, ylabel={API cost (\$)},
  symbolic x coords={DS-ZS (d1-ultra), DS-ZS (JEV 1.13), G-Eval, FineSurE},
  xtick={DS-ZS (d1-ultra), DS-ZS (JEV 1.13), G-Eval, FineSurE},
  ymin=0.01, ymax=30, ytick={0.01,0.1,1,10}, yticklabels={0.01,0.1,1,10}]
\addplot[cb={blueser}{vertical lines}] coordinates {(DS-ZS (d1-ultra),0.310) [0.31]};
\addplot[cb={costnavy}{crosshatch}] coordinates {(DS-ZS (JEV 1.13),0.643) [0.64]};
\addplot[cb={orangeser}{bricks}] coordinates {(G-Eval,3.11) [3.11]};
\addplot[cb={dropred}{north west lines}] coordinates {(FineSurE,9.37) [9.37]};

\nextgroupplot[cbpanel, title={(d)}, ylabel={Local evaluation time (s)},
  symbolic x coords={DS-FT, AlignScore, SummaC, MiniCheck, UniEval, QuestEval},
  xtick={DS-FT, AlignScore, SummaC, MiniCheck, UniEval, QuestEval},
  ymin=5, ymax=4000, ytick={10,100,1000}, yticklabels={10,100,1000}]
\addplot[cb={blueser}{vertical lines}] coordinates {(DS-FT,28.7) [28.7]};
\addplot[cb={costgrey}{bricks}] coordinates {(AlignScore,49.7) [49.7]};
\addplot[cb={costgrey}{dots}] coordinates {(SummaC,88.2) [88.2]};
\addplot[cb={costgrey}{crosshatch}] coordinates {(MiniCheck,68.8) [68.8]};
\addplot[cb={costgrey}{horizontal lines}] coordinates {(UniEval,8.3) [8.3]};
\addplot[cb={costgrey}{north east lines}] coordinates {(QuestEval,1479) [1479]};
\end{groupplot}
\end{tikzpicture}
\end{minipage}
\caption{Estimated API costs (a, c) and single-GPU evaluation time (b, d) per 1,000 summaries. UniEval uses reference-based relevance in (d).}
\label{fig:cost}
\end{figure}

\subsection{Evaluation Efficiency}
\label{sec:results:efficiency}

\paragraph{API cost.}
Figure~\ref{fig:cost} reports the estimated API cost and local evaluation time per 1,000 summaries.
Decision models directly return answer probabilities without generating ratings or reasoning traces.
For faithfulness, \methodzs{} costs only \$0.027 with d1-ultra and \$0.037 with JEV~1.13, compared with \$1.93 for G-Eval and \$4.50 for FineSurE, while achieving stronger overall faithfulness performance.
For coverage, \methodzs{} costs \$0.31 with d1-ultra and \$0.64 with JEV~1.13, compared with \$9.37 for FineSurE under the REALSumm workload of approximately 24 summaries per document.

\pgfplotsset{
  hb/.style 2 args={draw=#1, line width=0.5pt, fill=#1!10,
    postaction={pattern=#2, pattern color=#1!80}, area legend},
  hbaxis/.style={
    scale only axis, width=0.80\columnwidth, height=3.0cm,
    ybar=1.5pt, bar width=11pt,
    ymin=0.5, axis lines*=left, axis line style={black!35},
    ymajorgrids, grid style={black!18},
    yticklabel style={font=\scriptsize, text=black!60, /pgf/number format/fixed, /pgf/number format/precision=1,
      /pgf/number format/fixed zerofill},
    major tick style={black!35}, xtick style={draw=none}, xticklabels={},
    nodes near coords, every node near coord/.append style={font=\fontsize{5}{6}\selectfont, text=black!75,
      inner sep=1pt, /pgf/number format/fixed, /pgf/number format/precision=3, /pgf/number format/fixed zerofill,
      /pgf/number format/skip 0.},
    clip=false,
  },
}
\tikzset{hbbox/.style={rounded corners=2pt, inner sep=1.5pt, minimum height=0.62cm, text width=#1, align=center,
    font=\scriptsize, text=black!80, anchor=north}, hbbox/.default=2.9cm}
\colorlet{alignser}{black!60}
\colorlet{jevser}{blueser!60!black}
\colorlet{twobser}{blueser!50!cyan}
\newcommand{\hbkey}[2]{\tikz[baseline=-0.6ex]\draw[draw=#1, line width=0.5pt, fill=#1!10,
  postaction={pattern=#2, pattern color=#1!80}] (0,-0.09) rectangle (0.32,0.13);\hspace{3pt}}
\newcommand{\hblegend}[1]{%
  \node[anchor=south, font=\scriptsize, inner sep=0pt] at (#1) {%
    \begin{tabular}{@{}l@{\hspace{10pt}}l@{\hspace{10pt}}l@{}}
    \hbkey{alignser}{north west lines}AlignScore & \hbkey{blueser}{north east lines}DS-ZS (d1-ultra) & \hbkey{twobser}{dots}DS-FT\\
    \hbkey{dropred}{grid}FineSurE & \hbkey{jevser}{crosshatch dots}DS-ZS (JEV 1.13) &
    \end{tabular}};}

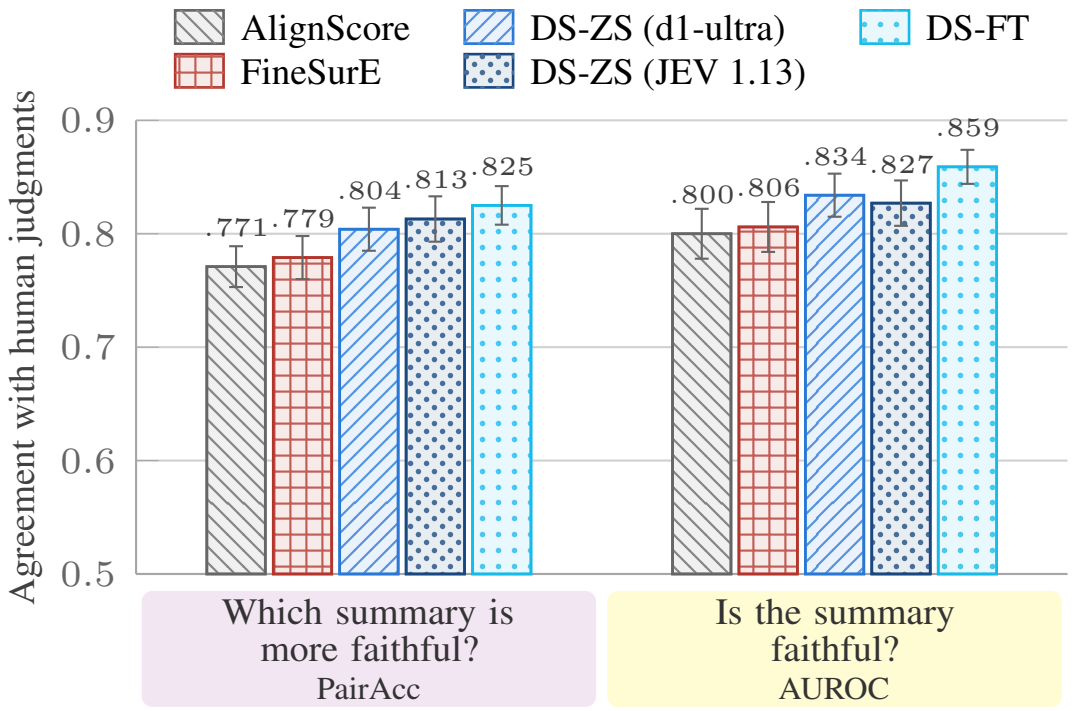
\begin{figure}[t]
\centering
\begin{tikzpicture}
\begin{axis}[hbaxis, ymax=0.9, ytick={0.5,0.6,0.7,0.8,0.9},
  ylabel={Agreement with human judgments}, ylabel style={font=\scriptsize, text=black!75, yshift=-4pt},
  symbolic x coords={pa,au}, xtick=data, enlarge x limits=0.5,
  every node near coord/.append style={yshift=4.5pt},
  hberr/.style={error bars/.cd, y dir=both, y explicit,
    error bar style={black!60, line width=0.4pt}, error mark options={rotate=90, mark size=1.3pt, black!60, line width=0.4pt}}]
\addplot[hb={alignser}{north west lines}, hberr] coordinates {(pa,0.771) +- (0,0.018) (au,0.800) +- (0,0.022)};
\addplot[hb={dropred}{grid}, hberr] coordinates {(pa,0.779) +- (0,0.019) (au,0.806) +- (0,0.022)};
\addplot[hb={blueser}{north east lines}, hberr] coordinates {(pa,0.804) +- (0,0.019) (au,0.834) +- (0,0.019)};
\addplot[hb={jevser}{crosshatch dots}, hberr] coordinates {(pa,0.813) +- (0,0.020) (au,0.827) +- (0,0.020)};
\addplot[hb={twobser}{dots}, hberr] coordinates {(pa,0.825) +- (0,0.017) (au,0.859) +- (0,0.015)};
\node[hbbox, fill=violet!10] at ([yshift=-3pt]axis cs:pa,0.5) {Which summary is\\[-1pt]more faithful?\\[-1pt]{\tiny PairAcc}};
\node[hbbox, fill=yellow!22] at ([yshift=-3pt]axis cs:au,0.5) {Is the summary\\[-1pt]faithful?\\[-1pt]{\tiny AUROC}};
\end{axis}
\hblegend{$(current axis.north)+(0,0.15cm)$}
\end{tikzpicture}
\caption{Agreement with human faithfulness judgments on \newsllm{} (3,649 summaries from 19 systems, including 16 LLMs). Error bars indicate 95\% bootstrap confidence intervals.}
\label{fig:human_faith}
\end{figure}

\paragraph{Local evaluation efficiency.}
On a single H200 NVL GPU, \methodtwob{} evaluates 1,000 summaries for faithfulness in 16.6 seconds, compared with 20.4 seconds for AlignScore, the fastest PLM-based evaluator.
For coverage, \methodtwob{} takes 28.7 seconds and is faster than all tested reference-free local evaluators.
\methodtwob{} also benefits from a simpler evaluation process: it evaluates each dimension at the summary level in a single forward pass, avoiding the repeated sentence-level or chunk-level judgments required by many existing evaluators.

\pgfplotsset{
  bb/.style 2 args={draw=#1, line width=0.5pt, fill=#1!12,
    postaction={pattern=#2, pattern color=#1!85}, area legend},
  bbgap/.style={draw=none, fill=none, nodes near coords={}, forget plot},
  bbpanel/.style={
    scale only axis, height=2.0cm, width=0.243\textwidth,%
    ybar=3.5pt, bar width=9.5pt,%
    symbolic x coords={X}, xtick=\empty, enlarge x limits=0.5,
    ymin=0, axis lines*=left, axis line style={black!60},
    ymajorgrids, grid style={black!30, dashed},
    yticklabel style={font=\footnotesize, text=black!85, /pgf/number format/fixed, /pgf/number format/precision=2},
    major tick style={black!60},
    title style={font=\footnotesize, yshift=-3pt},
    nodes near coords, every node near coord/.append style={font=\tiny, text=black, inner sep=1pt,
      /pgf/number format/fixed, /pgf/number format/precision=3, /pgf/number format/fixed zerofill,
      /pgf/number format/skip 0.},
    clip=false,
  },
  bbgroups/.style={},
}
\newcommand{\bbgrouplabels}{%
  \node[font=\scriptsize\itshape, text=black!85, anchor=north] at ([xshift=-26pt, yshift=-3pt]axis cs:X,0) {API, zero-shot};
  \node[font=\scriptsize\itshape, text=black!85, anchor=north] at ([xshift=32.5pt, yshift=-3pt]axis cs:X,0) {2B, fine-tuned};}

\colorlet{qwenpyes}{blueser!50!orangeser}%
\begin{figure*}[t]
\centering
\begin{tikzpicture}
\begin{groupplot}[group style={group size=3 by 1, horizontal sep=1.0cm}]
\nextgroupplot[bbpanel, title={(a) SummEval PairAcc $\uparrow$}, ymax=1, ytick={0,0.25,0.5,0.75,1},
  legend columns=7, legend to name=bbleg,
  legend style={draw=none, font=\scriptsize, /tikz/every even column/.append style={column sep=1.2pt}},
  legend image code/.code={\draw[#1] (0cm,-0.09cm) rectangle (0.26cm,0.13cm);}]
\addplot[bar shift=-45.5pt, bb={blueser}{north east lines}] coordinates {(X,0.947)};
\addplot[bar shift=-32.5pt, bb={blueser!60!black}{crosshatch dots}] coordinates {(X,0.937)};
\addplot[bar shift=-19.5pt, bb={orangeser}{grid}] coordinates {(X,0.922)};
\addplot[bar shift=-6.5pt, bb={dropred}{north west lines}] coordinates {(X,0.790)};
\addplot[bar shift=19.5pt, bb={blueser!50!cyan}{dots}] coordinates {(X,0.921)};
\addplot[bar shift=32.5pt, bb={orangeser!60!black}{horizontal lines}] coordinates {(X,0.741)};
\addplot[bar shift=45.5pt, bb={qwenpyes}{crosshatch}] coordinates {(X,0.856)};
\legend{d1-ultra, JEV 1.13, GPT-5.6-terra, DeepSeek-V4-Flash, d1-2B, {Qwen3.5-2B, Score}, {Qwen3.5-2B, $P(\mathrm{Yes})$}}
\bbgrouplabels

\nextgroupplot[bbpanel, title={(b) XSumFaith AUROC $\uparrow$}, ymax=1, ytick={0,0.25,0.5,0.75,1}]
\addplot[bar shift=-45.5pt, bb={blueser}{north east lines}] coordinates {(X,0.938)};
\addplot[bar shift=-32.5pt, bb={blueser!60!black}{crosshatch dots}] coordinates {(X,0.823)};
\addplot[bar shift=-19.5pt, bb={orangeser}{grid}] coordinates {(X,0.827)};
\addplot[bar shift=-6.5pt, bb={dropred}{north west lines}] coordinates {(X,0.546)};
\addplot[bar shift=19.5pt, bb={blueser!50!cyan}{dots}] coordinates {(X,0.788)};
\addplot[bar shift=32.5pt, bb={orangeser!60!black}{horizontal lines}] coordinates {(X,0.494)};
\addplot[bar shift=45.5pt, bb={qwenpyes}{crosshatch}] coordinates {(X,0.753)};
\bbgrouplabels

\nextgroupplot[bbpanel, title={(c) REALSumm PairAcc $\uparrow$}, ymax=0.7, ytick={0,0.2,0.4,0.6}]
\addplot[bar shift=-45.5pt, bb={blueser}{north east lines}] coordinates {(X,0.624)};
\addplot[bar shift=-32.5pt, bb={blueser!60!black}{crosshatch dots}] coordinates {(X,0.605)};
\addplot[bar shift=-19.5pt, bb={orangeser}{grid}] coordinates {(X,0.554)};
\addplot[bar shift=-6.5pt, bb={dropred}{north west lines}] coordinates {(X,0.523)};
\addplot[bar shift=19.5pt, bb={blueser!50!cyan}{dots}] coordinates {(X,0.632)};
\addplot[bar shift=32.5pt, bb={orangeser!60!black}{horizontal lines}] coordinates {(X,0.589)};
\addplot[bar shift=45.5pt, bb={qwenpyes}{crosshatch}] coordinates {(X,0.590)};
\bbgrouplabels
\end{groupplot}
\node[anchor=south] at ($(group c2r1.north) + (0,0.45cm)$) {\pgfplotslegendfromname{bbleg}};
\end{tikzpicture}
\caption{Comparison of decision and generative models using different scoring methods under the same evaluation criteria. Fine-tuned models share the same training data.}
\label{fig:backbone}
\end{figure*}
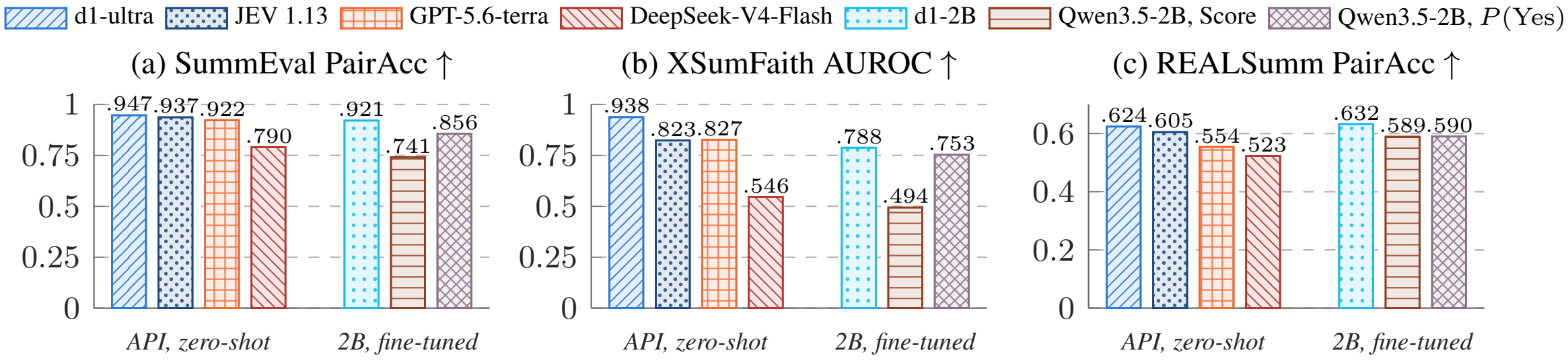

\subsection{Alignment with Human Judgments}
\label{sec:results:human}

Summaries in widely used benchmarks such as SummEval and REALSumm were generated by systems that predate modern LLMs.
To examine whether our findings extend to more recent summarization systems, we evaluate the 3,649 news summaries of \newsllm{}, generated by 19 systems, including 16 LLMs.
Each summary was independently judged for faithfulness by three human annotators.
We compare \method{} with the four baselines with the highest overall scores in Table~\ref{tab:faith}: two PLM-based evaluators, AlignScore and MiniCheck, and two prompt-based LLM judges, G-Eval and FineSurE.
Figure~\ref{fig:human_faith} shows the best-performing baseline of each type on \newsllm{}, AlignScore and FineSurE, and Appendix~\ref{app:human} reports all four.
We use the number of annotators who judged a summary faithful as its human rating for PairAcc, and treat summaries judged faithful by all annotators as positive examples for AUROC.

As shown in Figure~\ref{fig:human_faith}, all three \method{} variants outperform all four baselines in both PairAcc and AUROC ($p<0.01$).
Notably, \methodtwob{} achieves the highest PairAcc (0.825) and AUROC (0.859), outperforming the two hosted decision models.
All three variants also outperform the baselines when the evaluation is restricted to LLM-generated summaries (Appendix~\ref{app:human}).
These results demonstrate that a small decision model can learn to align its evaluation scores with human judgments beyond the data used for fine-tuning.

\section{Analysis}
\label{sec:analysis}

\subsection{Decision Models as Evaluators}
\label{sec:analysis:backbone}
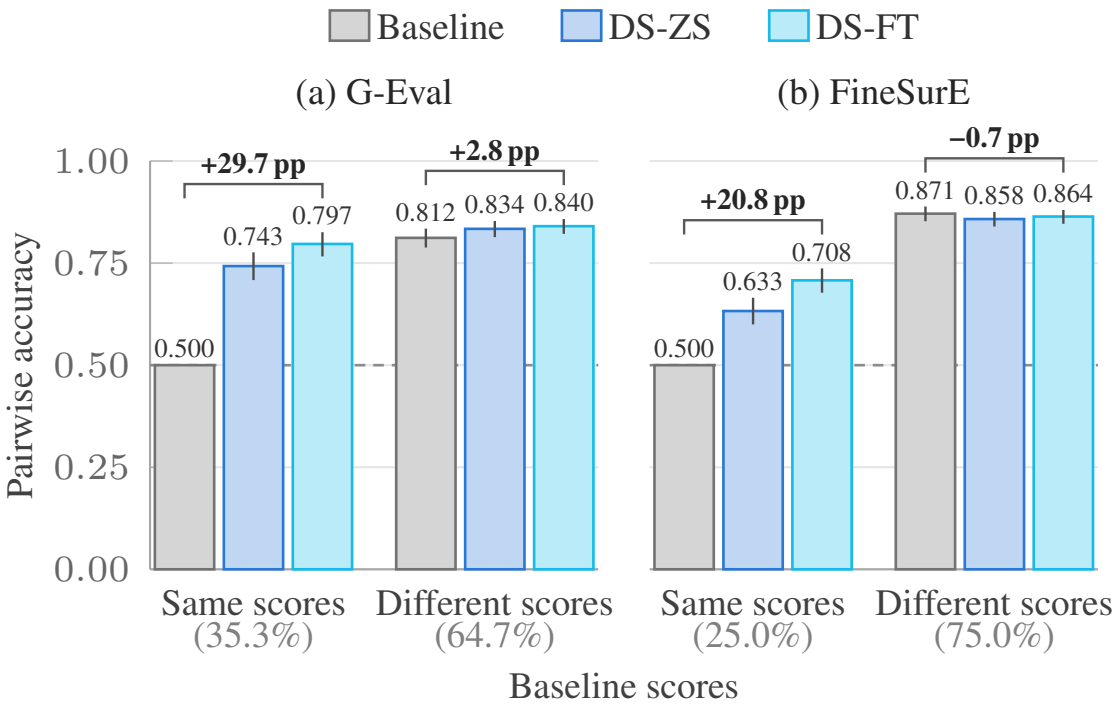
\begin{figure}[t]
\centering
\colorlet{twobser}{blueser!50!cyan}
\colorlet{basegray}{black!55}
\begin{tikzpicture}
\begin{axis}[name=pa,  scale only axis, width=0.385\columnwidth, height=2.7cm,
  xmin=0, xmax=6.5, ymin=0, ymax=1, clip=false,
  xtick={1.5,5.0},
  xticklabels={{Same scores\\[-2pt]\textcolor{black!50}{(35.3\%)}},{Different scores\\[-2pt]\textcolor{black!50}{(64.7\%)}}},
  xticklabel style={font=\scriptsize, text=black!75, align=center}, xtick style={draw=none},
  ytick={0,0.25,0.5,0.75,1}, yticklabel style={font=\scriptsize, text=black!60, /pgf/number format/fixed, /pgf/number format/precision=2, /pgf/number format/fixed zerofill},
  ymajorgrids, grid style={black!10}, axis lines*=left, axis line style={black!35}, major tick style={black!35},
  ylabel={Pairwise accuracy}, ylabel style={font=\scriptsize, text=black!75, yshift=-5pt},
]
\draw[black!45, dash pattern=on 2pt off 1.5pt, line width=0.5pt] (axis cs:0,0.5) -- (axis cs:6.5,0.5);
\filldraw[draw=basegray, line width=0.5pt, fill=basegray!30] (axis cs:0.07,0) rectangle (axis cs:0.93,0.5000);
\node[anchor=south, inner sep=0.6pt, text=black!80, font=\fontsize{5}{6}\selectfont] at (axis cs:0.50,0.5080) {0.500};
\filldraw[draw=blueser, line width=0.5pt, fill=blueser!30] (axis cs:1.07,0) rectangle (axis cs:1.93,0.7427);
\draw[black!70, line width=0.45pt] (axis cs:1.50,0.7084) -- (axis cs:1.50,0.7764);
\node[anchor=south, inner sep=0.6pt, text=black!80, font=\fontsize{5}{6}\selectfont] at (axis cs:1.50,0.7844) {0.743};
\filldraw[draw=twobser, line width=0.5pt, fill=twobser!30] (axis cs:2.07,0) rectangle (axis cs:2.93,0.7969);
\draw[black!70, line width=0.45pt] (axis cs:2.50,0.7664) -- (axis cs:2.50,0.8256);
\node[anchor=south, inner sep=0.6pt, text=black!80, font=\fontsize{5}{6}\selectfont] at (axis cs:2.50,0.8336) {0.797};
\draw[black!65, line width=0.45pt] (axis cs:0.50,0.9086) |- (axis cs:2.50,0.9436) -- (axis cs:2.50,0.9086);
\node[anchor=south, inner sep=0.8pt, text=black!85, font=\fontsize{5.5}{6.5}\selectfont\bfseries] at (axis cs:1.50,0.9436) {+29.7\,pp};
\filldraw[draw=basegray, line width=0.5pt, fill=basegray!30] (axis cs:3.57,0) rectangle (axis cs:4.43,0.8118);
\draw[black!70, line width=0.45pt] (axis cs:4.00,0.7881) -- (axis cs:4.00,0.8344);
\node[anchor=south, inner sep=0.6pt, text=black!80, font=\fontsize{5}{6}\selectfont] at (axis cs:4.00,0.8424) {0.812};
\filldraw[draw=blueser, line width=0.5pt, fill=blueser!30] (axis cs:4.57,0) rectangle (axis cs:5.43,0.8339);
\draw[black!70, line width=0.45pt] (axis cs:5.00,0.8136) -- (axis cs:5.00,0.8531);
\node[anchor=south, inner sep=0.6pt, text=black!80, font=\fontsize{5}{6}\selectfont] at (axis cs:5.00,0.8611) {0.834};
\filldraw[draw=twobser, line width=0.5pt, fill=twobser!30] (axis cs:5.57,0) rectangle (axis cs:6.43,0.8404);
\draw[black!70, line width=0.45pt] (axis cs:6.00,0.8216) -- (axis cs:6.00,0.8579);
\node[anchor=south, inner sep=0.6pt, text=black!80, font=\fontsize{5}{6}\selectfont] at (axis cs:6.00,0.8659) {0.840};
\draw[black!65, line width=0.45pt] (axis cs:4.00,0.9409) |- (axis cs:6.00,0.9759) -- (axis cs:6.00,0.9409);
\node[anchor=south, inner sep=0.8pt, text=black!85, font=\fontsize{5.5}{6.5}\selectfont\bfseries] at (axis cs:5.00,0.9759) {+2.8\,pp};
\node[anchor=south, font=\scriptsize, text=black!85, inner sep=0pt] at (axis cs:3.25,1.12) {(a) G-Eval};
\end{axis}
\begin{axis}[name=pb, at={($(pa.east)+(0.34cm,0)$)}, anchor=west, scale only axis, width=0.385\columnwidth, height=2.7cm,
  xmin=0, xmax=6.5, ymin=0, ymax=1, clip=false,
  xtick={1.5,5.0},
  xticklabels={{Same scores\\[-2pt]\textcolor{black!50}{(25.0\%)}},{Different scores\\[-2pt]\textcolor{black!50}{(75.0\%)}}},
  xticklabel style={font=\scriptsize, text=black!75, align=center}, xtick style={draw=none},
  ytick={0,0.25,0.5,0.75,1}, yticklabel style={font=\scriptsize, text=black!60, /pgf/number format/fixed, /pgf/number format/precision=2, /pgf/number format/fixed zerofill},
  ymajorgrids, grid style={black!10}, axis lines*=left, axis line style={black!35}, major tick style={black!35},
  yticklabels={}, y axis line style={draw=none}, ytick style={draw=none},
]
\draw[black!45, dash pattern=on 2pt off 1.5pt, line width=0.5pt] (axis cs:0,0.5) -- (axis cs:6.5,0.5);
\filldraw[draw=basegray, line width=0.5pt, fill=basegray!30] (axis cs:0.07,0) rectangle (axis cs:0.93,0.5000);
\node[anchor=south, inner sep=0.6pt, text=black!80, font=\fontsize{5}{6}\selectfont] at (axis cs:0.50,0.5080) {0.500};
\filldraw[draw=blueser, line width=0.5pt, fill=blueser!30] (axis cs:1.07,0) rectangle (axis cs:1.93,0.6326);
\draw[black!70, line width=0.45pt] (axis cs:1.50,0.5998) -- (axis cs:1.50,0.6652);
\node[anchor=south, inner sep=0.6pt, text=black!80, font=\fontsize{5}{6}\selectfont] at (axis cs:1.50,0.6732) {0.633};
\filldraw[draw=twobser, line width=0.5pt, fill=twobser!30] (axis cs:2.07,0) rectangle (axis cs:2.93,0.7078);
\draw[black!70, line width=0.45pt] (axis cs:2.50,0.6775) -- (axis cs:2.50,0.7370);
\node[anchor=south, inner sep=0.6pt, text=black!80, font=\fontsize{5}{6}\selectfont] at (axis cs:2.50,0.7450) {0.708};
\draw[black!65, line width=0.45pt] (axis cs:0.50,0.8200) |- (axis cs:2.50,0.8550) -- (axis cs:2.50,0.8200);
\node[anchor=south, inner sep=0.8pt, text=black!85, font=\fontsize{5.5}{6.5}\selectfont\bfseries] at (axis cs:1.50,0.8550) {+20.8\,pp};
\filldraw[draw=basegray, line width=0.5pt, fill=basegray!30] (axis cs:3.57,0) rectangle (axis cs:4.43,0.8711);
\draw[black!70, line width=0.45pt] (axis cs:4.00,0.8525) -- (axis cs:4.00,0.8886);
\node[anchor=south, inner sep=0.6pt, text=black!80, font=\fontsize{5}{6}\selectfont] at (axis cs:4.00,0.8966) {0.871};
\filldraw[draw=blueser, line width=0.5pt, fill=blueser!30] (axis cs:4.57,0) rectangle (axis cs:5.43,0.8579);
\draw[black!70, line width=0.45pt] (axis cs:5.00,0.8396) -- (axis cs:5.00,0.8755);
\node[anchor=south, inner sep=0.6pt, text=black!80, font=\fontsize{5}{6}\selectfont] at (axis cs:5.00,0.8835) {0.858};
\filldraw[draw=twobser, line width=0.5pt, fill=twobser!30] (axis cs:5.57,0) rectangle (axis cs:6.43,0.8640);
\draw[black!70, line width=0.45pt] (axis cs:6.00,0.8463) -- (axis cs:6.00,0.8802);
\node[anchor=south, inner sep=0.6pt, text=black!80, font=\fontsize{5}{6}\selectfont] at (axis cs:6.00,0.8882) {0.864};
\draw[black!65, line width=0.45pt] (axis cs:4.00,0.9716) |- (axis cs:6.00,1.0066) -- (axis cs:6.00,0.9716);
\node[anchor=south, inner sep=0.8pt, text=black!85, font=\fontsize{5.5}{6.5}\selectfont\bfseries] at (axis cs:5.00,1.0066) {\textminus0.7\,pp};
\node[anchor=south, font=\scriptsize, text=black!85, inner sep=0pt] at (axis cs:3.25,1.12) {(b) FineSurE};
\end{axis}
\node[anchor=south, font=\scriptsize, text=black!80, inner sep=0pt] at ($(pa.north)!0.5!(pb.north)+(0,0.78cm)$) {\tikz[baseline=-0.6ex]\filldraw[draw=basegray, line width=0.5pt, fill=basegray!30] (0,-0.08) rectangle (0.26,0.12);\,Baseline \hspace{7pt} \tikz[baseline=-0.6ex]\filldraw[draw=blueser, line width=0.5pt, fill=blueser!30] (0,-0.08) rectangle (0.26,0.12);\,DS-ZS \hspace{7pt} \tikz[baseline=-0.6ex]\filldraw[draw=twobser, line width=0.5pt, fill=twobser!30] (0,-0.08) rectangle (0.26,0.12);\,DS-FT};
\node[anchor=north, font=\scriptsize, text=black!75, inner sep=0pt] at ($(pa.south)!0.5!(pb.south)+(0,-0.68cm)$) {Baseline scores};
\end{tikzpicture}
\caption{Quality discrimination on summary pairs with different human ratings, grouped by whether the baseline assigns identical scores. Error bars indicate 95\% confidence intervals.}
\label{fig:tie_groups}
\end{figure}

\begin{figure}[t]
\centering
\begin{tikzpicture}
\begin{axis}[scale only axis, width=0.66\columnwidth, height=2.8cm,
  xmin=-0.3, xmax=3.3, xtick={0,1,2,3}, xticklabels={1--5,1--10,1--20,1--100},
  ymin=0, ymax=100, ytick={0,20,40,60,80,100},
  xlabel={G-Eval scoring range}, ylabel={Percentage (\%)},
  label style={font=\small, text=black!75}, xlabel style={yshift=2pt}, ylabel style={yshift=-4pt},
  ticklabel style={font=\small, text=black!65}, xtick style={draw=none},
  axis lines*=left, axis line style={black!35}, major tick style={black!35},
  ymajorgrids, grid style={black!10}, clip=false,
  every axis plot/.append style={line width=0.9pt, mark size=1.7pt},
]
\draw[upgreen, line width=0.8pt, dash pattern=on 3pt off 2pt] (axis cs:-0.3,82.6) -- (axis cs:3.3,82.6);
\node[anchor=south east, font=\footnotesize, text=upgreen!80!black, inner sep=1.5pt] at (axis cs:3.3,82.6) {DS-FT (82.6)};
\addplot[color=blueser, mark=*] coordinates {(0,71.0) (1,71.2) (2,72.3) (3,71.8)};
\addplot[color=black!55, mark=square*, dash pattern=on 3pt off 1.5pt, mark options={solid}] coordinates {(0,34.9) (1,29.9) (2,27.9) (3,23.8)};
\node[anchor=north, font=\footnotesize, text=black!80, inner sep=1pt, yshift=-2.8pt] at (axis cs:0,71.0) {71.0};
\node[anchor=south, font=\footnotesize, text=black!80, inner sep=1pt, yshift=2.8pt] at (axis cs:0,34.9) {34.9};
\node[anchor=north, font=\footnotesize, text=black!80, inner sep=1pt, yshift=-2.8pt] at (axis cs:1,71.2) {71.2};
\node[anchor=south, font=\footnotesize, text=black!80, inner sep=1pt, yshift=2.8pt] at (axis cs:1,29.9) {29.9};
\node[anchor=north, font=\footnotesize, text=black!80, inner sep=1pt, yshift=-2.8pt] at (axis cs:2,72.3) {72.3};
\node[anchor=south, font=\footnotesize, text=black!80, inner sep=1pt, yshift=2.8pt] at (axis cs:2,27.9) {27.9};
\node[anchor=north, font=\footnotesize, text=black!80, inner sep=1pt, yshift=-2.8pt] at (axis cs:3,71.8) {71.8};
\node[anchor=south, font=\footnotesize, text=black!80, inner sep=1pt, yshift=2.8pt] at (axis cs:3,23.8) {23.8};
\node[anchor=west, font=\footnotesize, text=blueser!85!black, inner sep=1pt] at (axis cs:3.12,71.8) {PairAcc};
\node[anchor=west, font=\footnotesize, text=black!65, inner sep=1pt] at (axis cs:3.12,23.8) {Tied pairs};
\end{axis}
\end{tikzpicture}
\caption{Effects of expanding G-Eval's scoring range on PairAcc and score ties, using one generated rating per summary. DS-FT is evaluated on the same samples.}
\label{fig:scoring_range}
\end{figure}
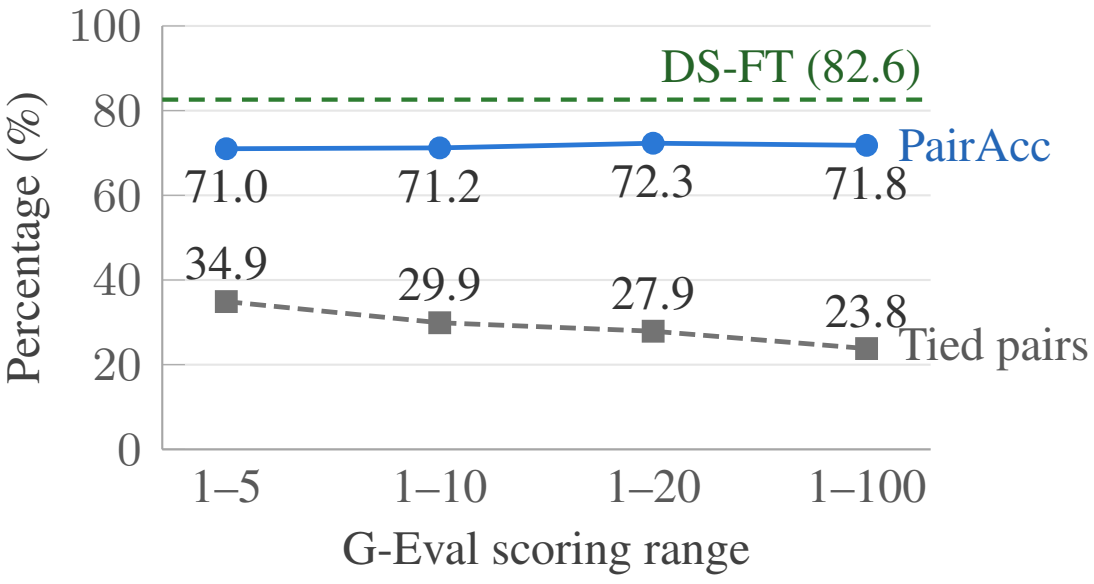

Decision models differ from generative LLMs not only in how they produce scores but also in their decision-oriented post-training.
To examine the roles of the underlying model and scoring mechanism, we compare decision and generative models under the same evaluation criteria (Figure~\ref{fig:backbone}).
Generative models express their estimated probability of a positive decision as a score from 0 to 100.
We also evaluate Qwen3.5-2B using normalized Yes/No token probabilities (Appendix~\ref{app:readout}).

\paragraph{Zero-shot models.}
Both decision models outperform GPT-5.6-terra and DeepSeek-V4-Flash on SummEval and REALSumm.

\paragraph{Fine-tuned models.}
Using the same 4,091 training examples and binary cross-entropy objective for probability-based scoring, d1-2B outperforms Qwen3.5-2B across all three metrics in Figure~\ref{fig:backbone}.
This advantage also holds in overall faithfulness (0.850 vs.\ 0.798, $p < 0.001$).
Both models achieve nearly identical mean AUROC on the four faithfulness training benchmarks before fine-tuning (0.761 vs.\ 0.763), whereas fine-tuning substantially improves d1-2B (0.828) but not Qwen3.5-2B (0.754).

These results suggest that our evaluation approach works particularly well with decision models.
We hypothesize that their advantages over generative LLM judges arise from two factors: the ability of decision probabilities to express fine-grained quality differences, which we examine in Section~\ref{sec:analysis:ties}, and their decision-oriented post-training, which may make them better suited to evaluation tasks.

\subsection{Fine-grained Score Discrimination}
\label{sec:analysis:ties}

Previous studies have shown that generated ratings often concentrate on a small number of scores, limiting their ability to distinguish responses of different quality~\citep{girrbach2025referencefree,gondara2026format}.
To examine how this affects summarization evaluation, we analyze 14,635 summary pairs with different human faithfulness ratings from \newsllm{}.
Averaged across source articles, G-Eval and FineSurE assign identical scores to 35.3\% and 25.0\% of summary pairs with different human ratings, respectively.
On these pairs, DS-FT achieves pairwise accuracies of 0.797 and 0.708 (Figure~\ref{fig:tie_groups}).
Approximately 85\% of DS-FT's improvement over G-Eval comes from such pairs (Appendix~\ref{app:ties}).
For FineSurE, these additional distinctions account for the entire net improvement.

Can this limitation be addressed by simply expanding the scoring range?
As shown in Figure~\ref{fig:scoring_range}, increasing G-Eval's scoring range from 1--5 to 1--100 reduces the proportion of tied pairs from 34.9\% to 23.8\%.
However, none of the wider scales significantly improves PairAcc over the 1--5 scale, and even the best-performing scale (1--20, 0.723) remains substantially below DS-FT (0.826).
Moreover, 58.3\% of the summaries still receive the maximum score on the 1--100 scale.
These results suggest that increasing the scoring range alone does not fully resolve this~\mbox{limitation} (\mbox{Appendix}~\ref{app:scoring_range}).

Probability-based scoring offers an alternative way to express quality differences.
As shown in Figure~\ref{fig:backbone}, fine-tuning Qwen3.5-2B for probability-based scoring instead of generated ratings improves its SummEval PairAcc from 0.741 to 0.856 and reduces its tie rate from 49.0\% to 1.4\% (Appendix~\ref{app:ranking}).
Both d1-ultra and DS-FT achieve strong ranking performance with almost no ties.
However, MiniCheck also rarely assigns identical scores, yet DS-FT outperforms it by 7.2 percentage points in PairAcc.

These findings suggest that effective evaluation depends not only on a model's ability to judge quality but also on its ability to express meaningful differences in quality.

Score discrimination also has implications for meta-evaluation, which compares evaluators against human judgments~\citep{deutsch-etal-2023-ties}.
On SummHay, many insights share the same human rating, and PairAcc and Spearman correlation treat tied scores differently.
Appendix~\ref{app:spearman} examines how reference label granularity contributes to the different evaluator rankings in Table~\ref{tab:coverage}.

\begin{table}[t]
\caption{Effects of evaluation granularity on coverage evaluation (REALSumm PairAcc). Sentence-level scores are averaged uniformly or weighted by importance.}
\label{tab:granularity}
\centering
\footnotesize
\setlength{\tabcolsep}{3pt}
\renewcommand{\arraystretch}{0.95}
\begin{tabular*}{\columnwidth}{@{\extracolsep{\fill}}l ccc@{}}
\toprule
& Summary-level & \multicolumn{2}{c}{Sentence-level} \\
\cmidrule(lr){2-2}\cmidrule(lr){3-4}
Model & Whole & Uniform & Weighted \\
\midrule
\multicolumn{4}{c}{\blk{(a) Zero-shot}} \\
DS-ZS (d1-ultra) & 0.564 & 0.613 & \best{0.624} \\
DS-ZS (JEV 1.13) & 0.553 & \best{0.608} & 0.605 \\
d1-2B & \best{0.619} & 0.577 & 0.586 \\
\midrule
\multicolumn{4}{c}{\blk{(b) Fine-tuned}} \\
DS-FT (d1-2B) & \best{0.632} & 0.567 & 0.563 \\
\bottomrule
\end{tabular*}
\end{table}

\subsection{Coverage Evaluation Granularity}
\label{sec:analysis:granularity}

To understand how evaluation granularity affects \method{}, we compare whole-summary and sentence-level coverage evaluation in Table~\ref{tab:granularity}.
d1-ultra and JEV~1.13 benefit from sentence-level evaluation, whereas d1-2B performs better at the summary level, with or without fine-tuning.
Interestingly, importance weighting further improves d1-ultra but not JEV~1.13.

Replacing DS-FT's sentence-level coverage judgments with those of d1-ultra improves its PairAcc from 0.563 to 0.609, whereas replacing importance weights has little effect (Appendix~\ref{app:granularity}).
This suggests that the appropriate evaluation granularity depends on the model's ability to assess sentence coverage.

\section{Conclusion}
\label{sec:conclusion}

In this work, we introduced Decision-as-a-Judge for summarization evaluation.
\methodzs{} achieves strong evaluation performance at a fraction of the cost of generative LLM judges, while \methodtwob{} provides a unified local evaluator with strong agreement with human judgments.
Our analysis further reveals how the underlying model, scoring mechanism, and evaluation granularity affect quality discrimination.
These findings motivate further exploration of decision models for evaluation tasks that primarily serve decision-making purposes.

\section*{Limitations}
Summarization quality is multidimensional~\citep{fabbri-etal-2021-summeval}.
In this work, we focus on faithfulness and coverage, two dimensions directly related to information preservation.
Other dimensions, such as coherence and fluency, remain interesting directions for exploring decision models as evaluators.

The criteria for evaluating summaries can depend on their intended audience and purpose~\citep{zhong-etal-2021-qmsum}.
Different users may have different information needs even when reading summaries of the same document.
Our study follows the criteria established by existing benchmarks, while evaluation tailored to diverse information needs warrants further investigation.

The rapid development of LLMs poses new challenges for summarization evaluation~\citep{zhang-etal-2024-benchmarking}.
As summarization capabilities improve, distinguishing between high-quality summaries may become increasingly challenging.
This motivates the continued development of both evaluation benchmarks and evaluators.

Human judgments of summary quality are not always consistent, particularly regarding which information is important~\citep{nenkova-passonneau-2004-evaluating,fabbri-etal-2021-summeval}.
Like much of the existing literature, our study uses aggregated human judgments as evaluation targets.
How evaluators can better account for individual preferences and differences in human judgments remains open.

\bibliography{custom}

\clearpage
\appendix
\etocdepthtag.toc{appendix}
\etocsettagdepth{mainmatter}{none}
\etocsettagdepth{appendix}{subsection}
\etocsettocstyle{\section*{Appendix Contents}\hyphenpenalty=10000}{\bigskip}
\tableofcontents
\section{Applications and Future Directions}
\label{app:applications}

\begin{table*}[t]
\caption{
Evaluation datasets. For the five training benchmarks, we report test-set statistics.
}
\label{tab:data}
\centering
\footnotesize
\renewcommand{\arraystretch}{0.95}
\begin{tabular*}{\textwidth}{@{\extracolsep{\fill}}l l l r l@{}}
\toprule
Benchmark & Domain & Dimension & Source documents & Evaluated items \\
\midrule
\multicolumn{5}{c}{\blk{(a) Training benchmarks (test sets)}} \\
SummEval~\citeyearpar{fabbri-etal-2021-summeval} & CNN/DM & Faithfulness & 10 & 160 summaries \\
XSumFaith~\citeyearpar{maynez-etal-2020-faithfulness} & XSum & Faithfulness & 24 & 91 summaries \\
QAGS~\citeyearpar{wang-etal-2020-asking} & CNN/DM, XSum & Faithfulness & 47 & 94 summaries \\
CoGenSumm~\citeyearpar{falke-etal-2019-ranking} & CNN/DM & Faithfulness & 7 & 28 summaries \\
REALSumm~\citeyearpar{bhandari-etal-2020-evaluating} & CNN/DM & Coverage & 10 & 237 summaries \\
\midrule
\multicolumn{5}{c}{\blk{(b) Transfer benchmarks}} \\
FRANK~\citeyearpar{pagnoni-etal-2021-understanding} & CNN/DM, XSum & Faithfulness & 350 & 3,456 sentences, 1,575 summaries \\
FactCC~\citeyearpar{kryscinski-etal-2020-evaluating} & CNN/DM & Faithfulness & 170 & 503 claims \\
TofuEval~\citeyearpar{tang-etal-2024-tofueval} & Interviews, meetings & Faithfulness & 30 & 1,510 sentences, 534 summaries \\
SummHay~\citeyearpar{laban-etal-2024-summary} & Conversations, news & Coverage & 3 haystacks & 1,419 summary--insight pairs \\
\midrule
\multicolumn{5}{c}{\blk{(c) Human alignment study}} \\
\newsllm{}~\citeyearpar{zhang-etal-2024-benchmarking} & CNN/DM, XSum & Faithfulness & 200 & 3,649 summaries \\
\bottomrule
\end{tabular*}
\end{table*}

The choice of an evaluator depends on the purpose of evaluation.
While some applications require detailed explanations of summary quality, many ultimately require a score, a ranking, or a decision.
\method{} offers several potential applications in which strong evaluation performance and low evaluation costs are particularly valuable:
\begin{itemize}[leftmargin=*, itemsep=2pt, topsep=3pt, parsep=0pt]
\item \textbf{Summary selection and reranking.} When multiple candidate summaries are available for the same document, \method{} can rank them according to faithfulness and coverage. Its strong pairwise ranking performance on summaries of the same source makes it particularly promising for candidate selection.
\item \textbf{Summarization system evaluation.} Our experiments assess agreement with human judgments at the summary level, but the results on \newsllm{}, whose summaries come from 19 systems, suggest that \method{} may also help compare the summarization capabilities of different language models. Such comparisons primarily require reliable quality scores rather than explanations for individual summaries.
\item \textbf{Large-scale evaluation.} The low evaluation cost makes \method{} potentially attractive for large-scale benchmarking, continuous quality monitoring, and training data selection. Extrapolating from Figure~\ref{fig:cost}, evaluating the faithfulness of one million summaries would cost about \$27 with DS-ZS (d1-ultra), compared with \$1,930 for G-Eval and \$4,500 for FineSurE under the same pricing and workload assumptions.
\item \textbf{Quality filtering.} \method{} could also serve as a quality gate for applications that rely on compressed information, such as retrieval-augmented generation and agent memory, with application-specific thresholds chosen on validation data.
\end{itemize}

Generative evaluators remain valuable when the purpose of evaluation is to identify specific factual errors, locate supporting evidence, or provide feedback for revision.
Rather than replacing generative evaluators, decision models offer an alternative when evaluation primarily serves a decision-making purpose.

An interesting direction for future work is to combine these two approaches.
Decision models could perform large-scale scoring, selection, and filtering, while generative models provide detailed diagnostic feedback when needed.
Such a combination could retain the benefits of generative evaluation without generating for every instance.

\paragraph{Beyond summarization.}
Our study focuses on summarization evaluation, but the findings motivate further exploration of decision models for other evaluation tasks.
For example, answer correctness in question answering and evidence grounding in retrieval-augmented generation may also benefit from direct probability-based evaluation.
It would be interesting to investigate how well decision models perform in these settings, both zero-shot and with task-specific fine-tuning.

\section{Benchmarks and Data Preparation}
\label{app:data}

\subsection{Benchmark Descriptions and Statistics}
Table~\ref{tab:data} lists the data we score.
SummEval provides graded expert ratings of factual consistency for multiple summaries of each article, and REALSumm measures how much of an article's human-annotated content each summary conveys; both allow us to compare an evaluator's ranking of summaries with the human ranking for the same article.
XSumFaith, QAGS, and CoGenSumm label each summary as faithful or not.
FRANK provides factuality judgments on news summaries and their sentences.
FactCC asks whether a source supports an individual claim.
TofuEval tests factual support in summaries of interview and meeting transcripts written about a given dialogue topic.
SummHay asks whether a summary covers individual target insights, using the human annotations released with the benchmark, which label each insight as fully, partially, or not covered (scored 1, 0.5, and 0); every evaluator receives the summary and the insight, without the source documents, and 191 of the 200 summaries enter the within-summary evaluation (Appendix~\ref{app:protocols}).

\subsection{Data Splits}
We split the five training benchmarks by source document to ensure disjoint training and test documents, and report results on the test splits.
The four transfer benchmarks are used exclusively for evaluation.
Since several benchmarks draw from common news corpora, we examine cross-benchmark source overlap using a 10\% 13-gram overlap threshold.
Excluding the nine overlapping test documents out of 651 (one in QAGS, four in FRANK, and four in FactCC) changes each affected score by at most 0.003 and the overall faithfulness score of \methodtwob{} from 0.850 to 0.849, without changing statistical significance.
This analysis concerns task-specific fine-tuning rather than possible exposure to public benchmarks during backbone pre-training~\citep{sainz-etal-2023-nlp,chen-etal-2025-benchmarking-large}.
Appendix~\ref{app:human_data} reports the corresponding analysis for \newsllm{}.

\subsection{Training Data Construction}
\label{app:traindata}

\begin{table}[t]
\caption{Training data of \methodtwob{}, drawn from the training splits of the five benchmarks in Section~\ref{sec:setup}.}
\label{tab:train}
\centering
\scriptsize
\setlength{\tabcolsep}{4pt}
\renewcommand{\arraystretch}{1.0}
\begin{tabular}{@{}l l r@{}}
\toprule
Dimension & Supervision & Examples \\
\midrule
Faithfulness & Summary-level expert ratings (SummEval) & 1,104 \\
Faithfulness & Human-annotated unsupported sentences & 656 \\
Faithfulness & Constructed supported sentences & 834 \\
Coverage & Whole-summary coverage scores (REALSumm) & 1,497 \\
\midrule
Total & & 4,091 \\
\bottomrule
\end{tabular}
\end{table}

Table~\ref{tab:train} summarizes the training data of \methodtwob{}.
The summary-level SummEval ratings are expert means rescaled to $[0,1]$, and REALSumm coverage scores are the shares of human-annotated content units each summary conveys.

For sentence-level faithfulness, human labels in the training splits are unevenly distributed and rarely contrast supported and unsupported content from the same source; XSumFaith, for instance, contains 611 unfaithful and only 67 faithful training summaries.
We therefore pair summaries that annotators judged unfaithful with supported sentences constructed from the same source documents.
The 656 human-annotated unsupported sentences are single-sentence summaries from XSumFaith (534) and QAGS (122), each paired with a constructed supported sentence.
We add 178 constructed supported sentences for summaries judged inconsistent in SummEval (expert mean below 4.5; 119) and CoGenSumm (59), for 834 in total.

Each supported sentence is generated by Gemma~4 (\texttt{gemma-4-26B-A4B-it}, temperature 0), which receives the source document and the unfaithful summary and is asked to replace the summary with exactly one grammatical sentence that uses only words and numbers from the source and adds no person, place, time, quantity or event absent from it.
A candidate is accepted only if it passes four checks: (1) it is a single sentence of 5 to 60 words that differs from the original summary; (2) every content word longer than three characters and every number occurs verbatim in the source; (3) Gemma~4, prompted separately as a factual-consistency verifier, labels it supported and quotes evidence from the source; and (4) an NLI model (DeBERTa-v3-base fine-tuned on MNLI, FEVER and ANLI) does not label it as contradicted by the source passage around this evidence.
A rejected candidate is regenerated up to two more times, with the reason for rejection added to the prompt.
Of 1,066 unfaithful summaries in the training splits, 928 (87.1\%) yield an accepted sentence; the 834 from documents in our internal training split are used for training.
Appendix~\ref{app:design} examines the contribution of these examples.

\section{Additional Analysis}
\label{app:results}

\subsection{Effects of Training}
\label{app:design}
\begin{table}[t]
\caption{
Effects of fine-tuning and constructed training examples on \methodtwob{}.
Overall is the ten-metric faithfulness average of Table~\ref{tab:faith}; coverage is evaluated within articles on REALSumm.
}
\label{tab:ablation}
\centering
\scriptsize
\setlength{\tabcolsep}{3.2pt}
\renewcommand{\arraystretch}{0.95}
\begin{tabular}{@{}l ccc@{}}
\toprule
& Faithfulness & \multicolumn{2}{c}{Coverage} \\
\cmidrule(lr){2-2}\cmidrule(lr){3-4}
Configuration & Overall $\uparrow$ & PairAcc $\uparrow$ & Spearman $\uparrow$ \\
\midrule
\rowcolor{ourrow} \methodtwob{} & 0.850 & 0.632 & 0.349 \\
\quad Without fine-tuning & 0.811 & 0.619 & 0.311 \\
\quad Without constructed examples & 0.831 & 0.625 & 0.332 \\
\bottomrule
\end{tabular}
\end{table}

Table~\ref{tab:ablation} examines the effects of fine-tuning and constructed training examples.
Fine-tuning improves overall faithfulness from 0.811 to 0.850 (paired bootstrap, $p<0.01$).
Removing the constructed supported sentences, with the training recipe and checkpoint selection unchanged, reduces the overall score to 0.831 ($p<0.01$), with a particularly pronounced effect on sentence-level faithfulness evaluation such as TofuEval (0.742 vs.\ 0.808).
Nevertheless, the model still achieves a higher overall faithfulness score than all baselines in Table~\ref{tab:faith}.

\subsection{Additional Model and Scoring Method Comparisons}
\label{app:readout}

\begin{table*}[t]
\caption{
Comparison of d1-2B and Qwen3.5-2B using the same evaluation criteria and different scoring methods.
All fine-tuned models use the same training data and schedule, with training objectives corresponding to their scoring methods.
Ties denotes the percentage of summary pairs with different expert ratings that receive identical scores.
Train. AUROC averages AUROC on the test splits of the four faithfulness training benchmarks.
}
\label{tab:readout}
\centering
\scriptsize
\setlength{\tabcolsep}{3.2pt}
\renewcommand{\arraystretch}{0.95}
\begin{tabular}{@{}ll ccccc@{}}
\toprule
& & \multicolumn{2}{c}{SummEval} & XSumFaith & & REALSumm \\
\cmidrule(lr){3-4}\cmidrule(lr){5-5}\cmidrule(lr){7-7}
Model & Scoring & PairAcc $\uparrow$ & Ties (\%) & AUROC $\uparrow$ & Train. AUROC $\uparrow$ & Spearman $\uparrow$ \\
\midrule
\multicolumn{7}{c}{\blk{(a) Zero-shot}} \\
d1-2B & $P(\mathrm{Yes})$ & \best{0.839} & 1.0 & 0.706 & 0.761 & \best{0.311} \\
Qwen3.5-2B & $P(\mathrm{Yes})$ & 0.806 & 0.0 & \best{0.802} & \best{0.763} & 0.156 \\
Qwen3.5-2B & Score & 0.722 & 31.2 & 0.500 & 0.583 & 0.034 \\
\midrule
\multicolumn{7}{c}{\blk{(b) Fine-tuned}} \\
\rowcolor{ourrow} d1-2B (\methodtwob{}) & $P(\mathrm{Yes})$ & \best{0.921} & 0.2 & \best{0.788} & \best{0.828} & \best{0.349} \\
Qwen3.5-2B & $P(\mathrm{Yes})$ & 0.856 & 1.4 & 0.753 & 0.754 & 0.239 \\
Qwen3.5-2B & Score & 0.741 & 49.0 & 0.494 & 0.665 & 0.270 \\
\bottomrule
\end{tabular}
\end{table*}

To examine whether probability-based scoring also benefits generative models, we additionally evaluate Qwen3.5-2B using $P(\mathrm{Yes})$. We keep ``Answer Yes or No.'' at the end of each question, disable thinking, and normalize the probabilities of the Yes and No tokens at the answer position; on average, these two tokens hold more than 95\% of the next-token probability in every evaluation set. The fine-tuned variant uses the same data and recipe as \methodtwob{}, with binary cross-entropy on this probability. Table~\ref{tab:readout} reports the in-domain results, which Section~\ref{sec:analysis:backbone} summarizes; here we add the remaining comparisons.

Fine-tuned with the same scoring method, d1-2B is also higher than Qwen3.5-2B on the transfer benchmarks FRANK (0.874 vs.\ 0.854) and FactCC (0.953 vs.\ 0.931). The two models are close on TofuEval sentences (0.808 vs.\ 0.791), on SummHay (Spearman 0.579 vs.\ 0.595) and on the human judgments of Section~\ref{sec:results:human} (PairAcc 0.825 vs.\ 0.818). Without fine-tuning, Qwen3.5-2B with $P(\mathrm{Yes})$ scoring achieves a similar mean AUROC on the four faithfulness training benchmarks to d1-2B (0.763 vs.\ 0.761) but a lower Spearman correlation on REALSumm (0.156 vs.\ 0.311).

\subsection{Coverage Evaluation Granularity}
\label{app:granularity}
Section~\ref{sec:analysis:granularity} shows that the sentence-level coverage judgments of \methodtwob{}, rather than its importance weights, limit its sentence-level evaluation.
We observe a similar pattern for GPT-5.6-terra: combined with the coverage judgments of d1-ultra, its importance scores yield a PairAcc of 0.611, whereas its own coverage scores with the importance weights of d1-ultra yield 0.561.

\subsection{Performance and Cost of Repeated Sampling}
\label{app:geval20}
Following the sampling strategy of G-Eval's original GPT-4 implementation~\citep{liu-etal-2023-g}, we average 20 sampled ratings from GPT-5.6-terra to examine the effect of repeated sampling on evaluation performance and cost.
Each rating comes from a separate request, with temperature and top-p left at their API defaults.
On the 368 summaries scored by all compared evaluators, repeated sampling improves G-Eval's SummEval PairAcc from 0.839 to 0.913 and its mean AUROC on the four faithfulness training benchmarks from 0.804 to 0.864, compared with 0.947 and 0.888 for d1-ultra, respectively.
The AUROC difference is not statistically significant ($p=0.14$).
However, these improvements come at a substantial cost: the estimated API cost increases to \$38 per 1,000 summaries, approximately 1,400 times that of d1-ultra (\$0.027).
Decision models offer an economical alternative by directly providing fine-grained evaluation scores without repeated generation.

\subsection{Effects of Prompt Formulation}
\label{app:robust}
\begin{table}[t]
\caption{
FRANK AUROC and SummHay Spearman of \method{} with the original questions and two paraphrases, all evaluated in a separate run.
}
\label{tab:prompt}
\centering
\scriptsize
\setlength{\tabcolsep}{3.2pt}
\renewcommand{\arraystretch}{0.95}
\begin{tabular}{@{}l ccc ccc@{}}
\toprule
 & \multicolumn{3}{c}{FRANK $\uparrow$} & \multicolumn{3}{c}{SummHay $\uparrow$} \\
\cmidrule(lr){2-4}\cmidrule(lr){5-7}
Model & Orig. & Para.~1 & Para.~2 & Orig. & Para.~1 & Para.~2 \\
\midrule
DS-ZS (d1-ultra) & 0.883 & 0.883 & 0.883 & 0.615 & 0.639 & 0.623 \\
DS-ZS (JEV 1.13) & 0.870 & 0.873 & 0.873 & 0.645 & 0.628 & 0.640 \\
DS-FT (d1-2B) & 0.874 & 0.875 & 0.877 & 0.579 & 0.604 & 0.598 \\
\bottomrule
\end{tabular}
\end{table}

\begin{table*}[t]
\caption{
Agreement with human faithfulness judgments overall, by dataset, and on LLM-generated summaries.
}
\label{tab:human_slices}
\centering
\scriptsize
\setlength{\tabcolsep}{3.2pt}
\renewcommand{\arraystretch}{0.95}
\begin{tabular}{@{}ll cc cc cc cc@{}}
\toprule
& & \multicolumn{2}{c}{All} & \multicolumn{2}{c}{CNN/DM} & \multicolumn{2}{c}{XSum} & \multicolumn{2}{c}{LLM-generated} \\
\cmidrule(lr){3-4}\cmidrule(lr){5-6}\cmidrule(lr){7-8}\cmidrule(lr){9-10}
Method & Backbone & PairAcc $\uparrow$ & AUROC $\uparrow$ & PairAcc $\uparrow$ & AUROC $\uparrow$ & PairAcc $\uparrow$ & AUROC $\uparrow$ & PairAcc $\uparrow$ & AUROC $\uparrow$ \\
\midrule
\multicolumn{10}{c}{\blk{(a) PLM-based evaluators}} \\
AlignScore & RoBERTa-base & 0.771\ci{0.018} & 0.800\ci{0.022} & 0.800 & 0.791 & 0.742 & 0.781 & 0.774 & 0.795 \\
MiniCheck & Flan-T5-L & 0.754\ci{0.021} & 0.772\ci{0.023} & 0.769 & 0.781 & 0.740 & 0.793 & 0.752 & 0.756 \\
\midrule
\multicolumn{10}{c}{\blk{(b) Prompt-based LLM judges}} \\
G-Eval & GPT-5.6-terra & 0.702\ci{0.021} & 0.755\ci{0.021} & 0.706 & 0.723 & 0.698 & 0.751 & 0.701 & 0.747 \\
FineSurE & GPT-5.6-terra & 0.779\ci{0.019} & 0.806\ci{0.022} & 0.845 & 0.825 & 0.714 & 0.764 & 0.793 & 0.808 \\
\midrule
\multicolumn{10}{c}{\blk{(c) \method{} (ours)}} \\
\rowcolor{ourrow} \methodzs{} & d1-ultra & 0.804\ci{0.019} & \second{0.834}\ci{0.019} & \second{0.862} & \second{0.854} & 0.747 & \second{0.812} & \best{0.826} & \second{0.840} \\
\rowcolor{ourrow} \methodzs{} & JEV 1.13 & \second{0.813}\ci{0.020} & 0.827\ci{0.020} & \best{0.866} & \best{0.859} & \second{0.760} & 0.795 & 0.819 & 0.829 \\
\rowcolor{ourrow} \methodtwob{} & d1-2B & \best{0.825}\ci{0.017} & \best{0.859}\ci{0.015} & 0.849 & 0.844 & \best{0.801} & \best{0.826} & \second{0.823} & \best{0.848} \\
\midrule
Summaries & & \multicolumn{2}{c}{3,649} & \multicolumn{2}{c}{1,862} & \multicolumn{2}{c}{1,787} & \multicolumn{2}{c}{3,049} \\
\bottomrule
\end{tabular}
\end{table*}

We evaluate the original questions and two paraphrases, written before scoring (Appendix~\ref{app:prompt_variants}), on FRANK for faithfulness and SummHay for coverage, all in a separate run.
Across the three decision models, paraphrasing changes FRANK AUROC by at most 0.003 and SummHay Spearman correlation by at most 0.025 (Table~\ref{tab:prompt}), indicating similar performance across the tested question formulations.

\subsection{Effects of Reference Label Granularity}
\label{app:spearman}
\begin{table}[t]
\caption{
Tie rates under different reference label granularities: $T_{\mathrm{same}}$ is the share of equal-label pairs to which an evaluator assigns identical scores, and $T_{\mathrm{diff}}$ the share of pairs with different labels to which it does so (\%).
}
\label{tab:cov_spearman}
\centering
\scriptsize
\setlength{\tabcolsep}{4pt}
\renewcommand{\arraystretch}{0.95}
\begin{tabular}{@{}l cc @{\hspace{12pt}} cc@{}}
\toprule
& \multicolumn{2}{c}{REALSumm} & \multicolumn{2}{c}{SummHay} \\
\cmidrule(lr){2-3}\cmidrule(lr){4-5}
Evaluator & $T_{\mathrm{same}}$ & $T_{\mathrm{diff}}$ & $T_{\mathrm{same}}$ & $T_{\mathrm{diff}}$ \\
\midrule
\multicolumn{5}{c}{\blk{(a) PLM-based evaluators}} \\
SummaC & 1.2 & 1.5 & 17.5 & 12.9 \\
AlignScore & 1.2 & 1.1 & 0.0 & 0.0 \\
MiniCheck & 1.2 & 0.5 & 0.0 & 0.0 \\
UniEval & -- & -- & 0.0 & 0.0 \\
\midrule
\multicolumn{5}{c}{\blk{(b) QA-based evaluators}} \\
QuestEval & 5.8 & 4.3 & 9.5 & 7.4 \\
\midrule
\multicolumn{5}{c}{\blk{(c) Prompt-based LLM judges}} \\
G-Eval & 49.4 & 50.0 & 55.0 & 18.3 \\
FineSurE & 30.0 & 25.0 & 76.6 & 45.5 \\
\midrule
\multicolumn{5}{c}{\blk{(d) \method{} (ours)}} \\
\rowcolor{ourrow} DS-ZS (d1-ultra) & 0.0 & 0.0 & 0.2 & 0.1 \\
\rowcolor{ourrow} DS-ZS (JEV 1.13) & 0.0 & 0.0 & 4.0 & 0.9 \\
\rowcolor{ourrow} DS-FT (d1-2B) & 7.0 & 4.3 & 0.4 & 0.0 \\
\midrule
Equal-label pairs (\%) & \multicolumn{2}{c}{6.3} & \multicolumn{2}{c}{42.2} \\
\bottomrule
\end{tabular}
\end{table}

On REALSumm, PairAcc and Spearman correlation rank the evaluators identically, whereas on SummHay, G-Eval achieves the highest Spearman correlation but a lower PairAcc than both zero-shot \method{} variants (Table~\ref{tab:coverage}).
We examine how the granularity of reference labels contributes to this difference.

For two items with reference labels $h_i, h_j$ and evaluator scores $s_i, s_j$, we distinguish two kinds of tied predictions: $T_{\mathrm{same}}$ $= P(s_i = s_j \mid h_i = h_j)$ measures how often an evaluator reproduces ties in the reference labels, and $T_{\mathrm{diff}}$ $= P(s_i = s_j \mid h_i \neq h_j)$ measures how often it fails to express a quality difference that the reference labels establish.
Both rates, like the shares of equal-label pairs, are pooled over all pairs within the evaluation groups used for PairAcc rather than averaged over groups.
SummHay labels take only three values, so 42\% of insight pairs within a summary share the same label, compared with 6\% of summary pairs within a REALSumm article (Table~\ref{tab:cov_spearman}).
On SummHay, G-Eval and FineSurE assign identical scores to 55\% and 77\% of the equal-label pairs, but also to 18\% and 46\% of the pairs with different labels.
All three \method{} variants keep $T_{\mathrm{same}}$ at most 4\% and $T_{\mathrm{diff}}$ at most 1\%.
Discrete outputs therefore reproduce many reference ties, but they also collapse many distinctions that the reference labels make.

Spearman correlation and PairAcc treat these two kinds of pairs differently.
For a group of $n$ items with nonconstant reference labels and tie groups of sizes $t_1, \ldots, t_k$, Spearman correlation with average ranks has the following upper bound for predictions without ties:
\[
\rho_{\max} = \sqrt{1 - \frac{\sum_{j=1}^{k} (t_j^3 - t_j)}{n^3 - n}}.
\]
Under perfect ordering across reference label groups, the covariance between predicted and reference ranks equals the variance of the reference ranks, yielding this bound.
Averaged over evaluation groups, the upper bound is 0.994 on REALSumm and 0.846 on SummHay.
PairAcc instead evaluates pairs with different reference labels, a complementary measure of ranking agreement.

\subsection{Mean Absolute Error}
\label{app:mae}
Table~\ref{tab:mae} reports the mean absolute error between evaluator scores and human judgments on a common $[0,1]$ scale.
\methodtwob{} achieves the lowest MAE on SummEval and d1-ultra on REALSumm, while all PLM-based evaluators exceed 0.46 on REALSumm.
\begin{table}[t]
\caption{
MAE between evaluator scores and human judgments on a common $[0,1]$ scale: SummEval expert consistency ratings and REALSumm coverage scores.
}
\label{tab:mae}
\centering
\scriptsize
\setlength{\tabcolsep}{4pt}
\renewcommand{\arraystretch}{0.95}
\begin{tabular}{@{}l cc@{}}
\toprule
Evaluator & SummEval MAE $\downarrow$ & REALSumm MAE $\downarrow$ \\
\midrule
SummaC~\citeyearpar{laban-etal-2022-summac} & 0.169 & 0.462 \\
AlignScore~\citeyearpar{zha-etal-2023-alignscore} & 0.126 & 0.493 \\
MiniCheck~\citeyearpar{tang-etal-2024-minicheck} & 0.127 & 0.501 \\
UniEval~\citeyearpar{zhong-etal-2022-towards} & 0.161 & -- \\
QuestEval~\citeyearpar{scialom-etal-2021-questeval} & 0.513 & 0.195 \\
G-Eval~\citeyearpar{liu-etal-2023-g} & \second{0.043} & 0.163 \\
FineSurE~\citeyearpar{song-etal-2024-finesure} & 0.081 & 0.137 \\
DS-ZS (d1-ultra) & 0.091 & \best{0.114} \\
DS-ZS (JEV 1.13) & 0.126 & 0.146 \\
DS-FT (d1-2B) & \best{0.039} & \second{0.119} \\
\bottomrule
\end{tabular}
\end{table}

\subsection{Effects of Judge Backbones on Evaluation Performance and Cost}
\label{app:judge_backbone}
\begin{table*}[t]
\caption{Evaluation performance and estimated API cost per 1,000 summaries with different judge backbones. All metrics are computed on the items scored by every listed evaluator, with 95\% confidence interval half-widths.}
\label{tab:judge_backbone}
\centering
\footnotesize
\setlength{\tabcolsep}{4pt}
\begin{tabular*}{\textwidth}{@{\extracolsep{\fill}}ll ccc cc@{}}
\toprule
& & Faithfulness & REALSumm & SummHay & \multicolumn{2}{c}{API cost (\$)} \\
\cmidrule(lr){6-7}
Evaluator & Backbone & Overall & PairAcc & PairAcc & Faith. & Cov. \\
\midrule
G-Eval & GPT-5.6-terra & 0.804\ci{0.037} & 0.538\ci{0.048} & 0.832\ci{0.025} & 1.93 & 3.11 \\
G-Eval & DeepSeek-V4-Flash & 0.782\ci{0.037} & 0.537\ci{0.051} & 0.800\ci{0.027} & 0.31 & 0.55 \\
FineSurE & GPT-5.6-terra & 0.787\ci{0.037} & 0.611\ci{0.065} & 0.704\ci{0.026} & 4.50 & 9.37 \\
FineSurE & DeepSeek-V4-Flash & 0.791\ci{0.037} & 0.593\ci{0.077} & 0.724\ci{0.028} & 0.62 & 0.99 \\
\midrule
\rowcolor{ourrow} DS-ZS & d1-ultra & 0.881\ci{0.025} & 0.608\ci{0.066} & 0.843\ci{0.028} & 0.027 & 0.31 \\
\rowcolor{ourrow} DS-ZS & JEV~1.13 & 0.863\ci{0.036} & 0.599\ci{0.080} & 0.862\ci{0.027} & 0.037 & 0.64 \\
\bottomrule
\end{tabular*}
\end{table*}

To examine the effect of judge backbones on evaluation performance and cost, we additionally evaluate G-Eval and FineSurE with DeepSeek-V4-Flash, a lower-cost generative model, while retaining their respective evaluation protocols.
Table~\ref{tab:judge_backbone} compares them on the items scored by all listed evaluators, excluding content-filtered requests, unparsable outputs, and two REALSumm documents for which FineSurE's key-fact extraction failed (Appendix~\ref{app:failures}).
Costs follow Appendix~\ref{app:efficiency}, using the logged token usage of the DeepSeek-V4-Flash requests.
The lower-cost backbone reduces the estimated API cost of both judges by a factor of 6 to 10. Their faithfulness evaluation still costs 8 to 23 times as much as \methodzs{}, and their coverage evaluation costs \$0.55 and \$0.99, compared with \$0.31 and \$0.64 for \methodzs{}. Their faithfulness performance changes little: G-Eval's Overall decreases from 0.804 to 0.782 ($p=0.053$), and FineSurE's remains similar (0.787 vs.\ 0.791).
On SummHay, the DeepSeek-V4-Flash backbone lowers G-Eval's PairAcc from 0.832 to 0.800 but raises FineSurE's from 0.704 to 0.724; the REALSumm differences between backbones are not significant.
Both \methodzs{} variants achieve significantly higher Overall than the DeepSeek-V4-Flash judges ($p<0.001$), as well as higher SummHay PairAcc ($p\leq0.001$).
Using a lower-cost generative backbone reduces API costs, while both decision models retain significant advantages in overall faithfulness and SummHay PairAcc.

\section{Alignment with Human Judgments}
\label{app:human}

\subsection{Data and Evaluation Protocol}
\label{app:human_data}
\newsllm{} is built from the human evaluation of \citet{zhang-etal-2024-benchmarking}, who release 3,700 summaries of 100 CNN/DM and 100 XSum articles of at most 512 words, written by 19 systems; 51 summaries have no text and are left out. Three crowd workers judged each summary faithful or not, and the gold score is the number of faithful votes (Krippendorff's $\alpha$ = 0.518). Identical summaries of the same article are scored once. PairAcc compares summaries of the same article with different vote counts, and AUROC treats the summaries that all three raters judged faithful as positive. G-Eval and FineSurE returned usable scores for 3,611 and 3,610 of the 3,649 summaries, respectively. To examine the effect of source-document overlap, we additionally evaluate the 3,522 summaries from 193 articles not present in the fine-tuning data of \methodtwob{}. The excluded seven articles appear with different summaries in the training data. \methodtwob{} achieves a PairAcc of 0.822 and an AUROC of 0.856, compared with 0.825 and 0.859 on the full collection. All three variants continue to outperform all four baselines ($p<0.01$).

\subsection{Results by Subset}
Table~\ref{tab:human_slices} reports all four baselines on all summaries, by dataset, and, in the last columns, on the 16 LLM systems only.
All three \method{} variants outperform all four baselines on every subset.

\section{Fine-grained Score Discrimination}
\label{app:error}

\subsection{Natural Tie Analysis}
\label{app:ties}
\begin{table*}[t]
\caption{
Natural tie analysis on \newsllm{}.
Same and Different give pairwise accuracy on the pairs to which the baseline assigns identical or different scores, and the two
contribution columns split the gain $\Delta$ in overall pairwise accuracy into the two weighted terms of Eq.~\eqref{eq:tie_decomposition}.
95\% confidence intervals are reported as half-widths.
}
\label{tab:ties}
\centering
\scriptsize
\setlength{\tabcolsep}{4pt}
\renewcommand{\arraystretch}{0.95}
\begin{tabular}{@{}lc l ccc c cc@{}}
\toprule
& & & \multicolumn{3}{c}{PairAcc $\uparrow$} & & \multicolumn{2}{c}{Contribution to $\Delta$} \\
\cmidrule(lr){4-6}\cmidrule(lr){8-9}
Baseline & Tie rate & Evaluator & Same & Different & Overall & $\Delta$ & Same & Different \\
\midrule
G-Eval & 35.3\%\ci{3.1} & G-Eval & 0.500 & 0.812\ci{0.023} & 0.702\ci{0.021} & & & \\
\rowcolor{ourrow} & & DS-ZS & 0.743\ci{0.034} & 0.834\ci{0.020} & 0.802\ci{0.019} & +0.100\ci{0.021} & +0.086\ci{0.016} & +0.014\ci{0.008} \\
\rowcolor{ourrow} & & DS-FT & 0.797\ci{0.030} & 0.840\ci{0.018} & 0.825\ci{0.016} & +0.123\ci{0.022} & +0.105\ci{0.016} & +0.018\ci{0.012} \\
\midrule
FineSurE & 25.0\%\ci{2.5} & FineSurE & 0.500 & 0.871\ci{0.018} & 0.778\ci{0.019} & & & \\
\rowcolor{ourrow} & & DS-ZS & 0.633\ci{0.033} & 0.858\ci{0.018} & 0.802\ci{0.019} & +0.023\ci{0.014} & +0.033\ci{0.009} & \textminus{}0.010\ci{0.009} \\
\rowcolor{ourrow} & & DS-FT & 0.708\ci{0.030} & 0.864\ci{0.017} & 0.825\ci{0.016} & +0.047\ci{0.018} & +0.052\ci{0.010} & \textminus{}0.005\ci{0.013} \\
\midrule
MiniCheck & 0.03\% & MiniCheck & 0.500 & 0.753\ci{0.021} & 0.753\ci{0.021} & & & \\
\rowcolor{ourrow} & & DS-ZS & 0.500 & 0.802\ci{0.019} & 0.802\ci{0.019} & +0.049\ci{0.022} & 0.000 & +0.049\ci{0.022} \\
\rowcolor{ourrow} & & DS-FT & 0.500 & 0.825\ci{0.016} & 0.825\ci{0.016} & +0.072\ci{0.016} & 0.000 & +0.072\ci{0.016} \\
\bottomrule
\end{tabular}
\end{table*}

Section~\ref{sec:analysis:ties} examines whether \method{} distinguishes summaries that baselines score identically, using \newsllm{} (Appendix~\ref{app:human}).
We use the 3,579 summaries that receive usable scores from all evaluators, which yield 14,635 pairs of summaries of the same article with different numbers of faithful votes across 197 articles.
The overall PairAcc on this common set therefore differs slightly from Table~\ref{tab:human_slices} (e.g., 0.753 vs.\ 0.754 for MiniCheck).
DS-ZS uses d1-ultra and DS-FT uses d1-2B.

As in PairAcc, all quantities are computed within each article and then averaged over articles.
For a baseline $B$, let $n_d$ be the number of pairs in article $d$ and $T_d$ the subset to which $B$ assigns identical scores.
The tie rate $t$ is the average of $|T_d|/n_d$ over articles: 35.3\% for G-Eval and 25.0\% for FineSurE, compared with 32.3\% and 29.3\% of the pooled pairs.
The PairAcc of an evaluator on the pairs with the same baseline scores, $A^{\mathrm{same}}$, averages its accuracy on $T_d$ over articles with weights $|T_d|/n_d$, and $A^{\mathrm{diff}}$ is defined analogously on the remaining pairs, so that the overall PairAcc equals $t A^{\mathrm{same}} + (1-t) A^{\mathrm{diff}}$.
Since the baseline receives half credit for every pair it ties, the gain of \method{} over $B$ in overall PairAcc decomposes exactly as
\begin{equation}
\Delta = t\,\bigl(A^{\mathrm{same}}_{\mathrm{DS}} - 0.5\bigr) + (1-t)\,\bigl(A^{\mathrm{diff}}_{\mathrm{DS}} - A^{\mathrm{diff}}_{B}\bigr).
\label{eq:tie_decomposition}
\end{equation}
Figure~\ref{fig:tie_groups} shows $A^{\mathrm{same}}$ and $A^{\mathrm{diff}}$, and its brackets give the unweighted differences within each group.
The contributions of the two groups to $\Delta$ are the weighted terms of Eq.~\eqref{eq:tie_decomposition}, reported in Table~\ref{tab:ties}.
Confidence intervals are computed from 5,000 bootstrap resamples of articles.
We test whether $A^{\mathrm{same}}_{\mathrm{DS}}$ differs from 0.5 and whether each contribution differs from zero with two-sided bootstrap tests, and apply the Benjamini--Hochberg correction across the comparisons in Table~\ref{tab:ties}.

Pairs tied by G-Eval account for 86\% and 85\% of the net gains of DS-ZS and DS-FT, respectively.
For FineSurE, such pairs account for more than the entire net improvement (Table~\ref{tab:ties}).
Both \method{} variants perform significantly above chance on pairs tied by either baseline ($q < 0.001$).

\subsection{Ranking Outcomes on SummEval}
\label{app:ranking}

\begin{figure}[t]
\centering
\begin{tikzpicture}
\begin{axis}[
  scale only axis, width=0.40\columnwidth, height=2.6cm,
  xbar stacked, bar width=7pt,
  xmin=0, xmax=100,
  ymin=-0.6, ymax=5.4,
  ytick={0,1,2,3.6,4.6},
  yticklabels={
    {d1-2B, $P(\mathrm{Yes})$},
    {Qwen3.5-2B, $P(\mathrm{Yes})$},
    {Qwen3.5-2B, Score},
    {d1-ultra, $P(\mathrm{Yes})$},
    {GPT-5.6-terra, Score}},
  yticklabel style={font=\scriptsize, text=black!80},
  y tick label style={align=right},
  xtick={0,25,50,75,100},
  xticklabels={0,25,50,75,100},
  xticklabel style={font=\scriptsize, text=black!60},
  xlabel={Share of summary pairs (\%)},
  xlabel style={font=\footnotesize, text=black!75},
  axis lines*=left,
  axis line style={black!35},
  major tick style={black!35},
  ytick style={draw=none},
  xmajorgrids, grid style={black!8},
  axis on top=false,
  legend style={
    at={(0.5,1.12)}, anchor=south, legend columns=3,
    draw=none, font=\scriptsize, column sep=2pt,
    /tikz/every even column/.append style={column sep=5pt},
  },
  legend image code/.code={\draw[#1, draw=none] (0cm,-0.08cm) rectangle (0.28cm,0.08cm);},
  clip=false,
]
\addplot[fill=black!22, draw=white, line width=0.6pt]
  coordinates {(92.0,0) (84.9,1) (49.6,2) (94.7,3.6) (88.1,4.6)};
\addplot[fill=orangeser, draw=white, line width=0.6pt]
  coordinates {(0.2,0) (1.4,1) (49.0,2) (0,3.6) (8.1,4.6)};
\addplot[fill=black!65, draw=white, line width=0.6pt]
  coordinates {(7.8,0) (13.8,1) (1.4,2) (5.3,3.6) (3.8,4.6)};
\legend{Right order, Same score, Wrong order}

\node[anchor=south east, font=\scriptsize\itshape, text=black!55, inner sep=0pt, xshift=-3pt]
  at (axis cs:0,5.05) {API, zero-shot};
\node[anchor=south east, font=\scriptsize\itshape, text=black!55, inner sep=0pt, xshift=-3pt]
  at (axis cs:0,2.45) {2B, fine-tuned};

\node[anchor=south west, font=\scriptsize, text=black!55, inner sep=0pt, xshift=4pt] at (axis cs:100,5.05) {PairAcc};
\tikzset{pairacc/.style={anchor=west, font=\scriptsize, text=black!80, inner sep=0pt, xshift=4pt}}
\node[pairacc] at (axis cs:100,0) {0.921};
\node[pairacc] at (axis cs:100,1) {0.856};
\node[pairacc] at (axis cs:100,2) {0.741};
\node[pairacc] at (axis cs:100,3.6) {0.947};
\node[pairacc] at (axis cs:100,4.6) {0.922};
\end{axis}
\end{tikzpicture}
\caption{
Ranking outcomes for summary pairs from the same SummEval article with different expert ratings.
Shares are averaged over articles, and PairAcc gives half credit to ties.
}
\label{fig:ties}
\end{figure}
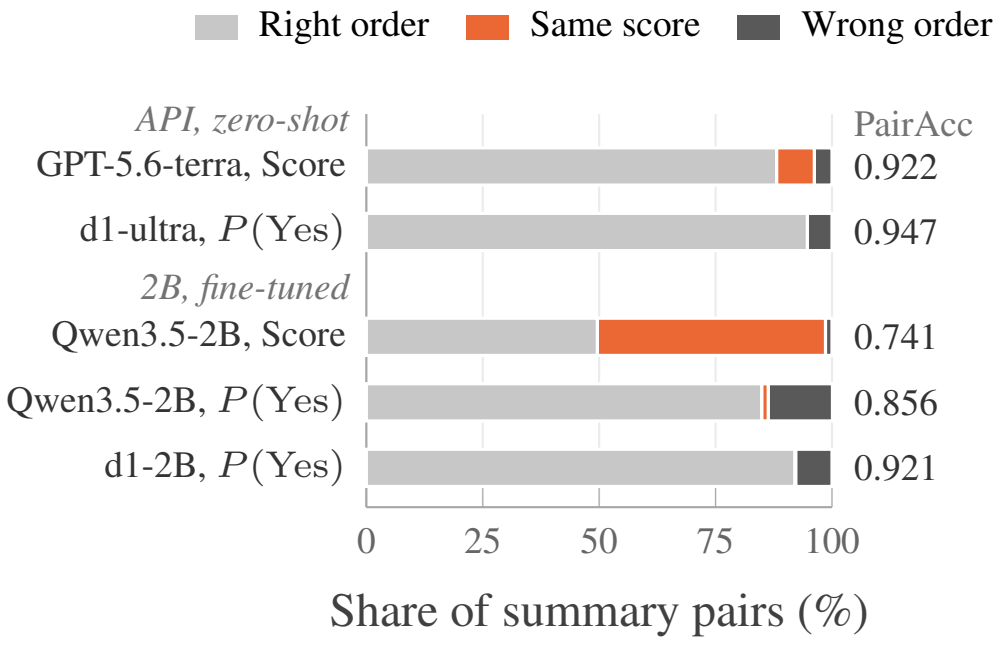

Figure~\ref{fig:ties} shows how the models in Figure~\ref{fig:backbone} rank pairs of SummEval summaries of the same article with different expert ratings.
The 0--100 ratings generated by GPT-5.6-terra and fine-tuned Qwen3.5-2B assign identical scores to 8.1\% and 49.0\% of these pairs, respectively.
Qwen3.5-2B fine-tuned on the same data to output $P(\mathrm{Yes})$ instead has a tie rate of 1.4\% and a PairAcc of 0.856, compared with 0.741 for the model fine-tuned to generate ratings.
d1-ultra distinguishes every pair, and \methodtwob{} distinguishes all but one.

\subsection{G-Eval Scoring Range}
\label{app:scoring_range}
\begin{table}[t]
\caption{
G-Eval with different scoring ranges on \newsllm{}.
Tied pairs and the share of summaries at the maximum score are given in percent.
95\% confidence intervals are reported as half-widths.
}
\label{tab:scoring_range}
\centering
\scriptsize
\setlength{\tabcolsep}{3.5pt}
\begin{tabular}{@{}l cc cc@{}}
\toprule
Evaluator & PairAcc $\uparrow$ & Tied pairs & Distinct & At max. \\
\midrule
G-Eval 1--5 & 0.710\ci{0.021} & 34.9\ci{3.1} & 5 & 66.3 \\
G-Eval 1--10 & 0.712\ci{0.022} & 29.9\ci{3.2} & 10 & 62.1 \\
G-Eval 1--20 & 0.723\ci{0.022} & 27.9\ci{3.1} & 20 & 63.0 \\
G-Eval 1--100 & 0.718\ci{0.022} & 23.8\ci{2.9} & 65 & 58.3 \\
\midrule
\rowcolor{ourrow} DS-ZS & 0.804\ci{0.019} & 0.2 & & \\
\rowcolor{ourrow} DS-FT & 0.826\ci{0.016} & 0.2 & & \\
\bottomrule
\end{tabular}
\end{table}

Figure~\ref{fig:scoring_range} varies the scoring range of G-Eval on \newsllm{}.
We keep GPT-5.6-terra, the evaluation criteria, the evaluation steps and the decoding settings unchanged, replace only the range in the prompt with 1--5, 1--10, 1--20 or 1--100, and score each summary once.
We use the 3,603 summaries from 198 articles that receive usable scores in all four settings and from both \method{} variants; the other summaries were blocked by the API content filter or declined by the model.
As in PairAcc, tie rates are averaged over articles.
The 1--5 setting is scored again and reaches a PairAcc of 0.710, compared with 0.702 for the original G-Eval run (Table~\ref{tab:human_slices}).
Figure~\ref{fig:tie_groups} uses the original run on the common set of Appendix~\ref{app:ties}, so its G-Eval results differ slightly from those in Figure~\ref{fig:scoring_range}.

Table~\ref{tab:scoring_range} reports all settings.
Relative to 1--5, the tie rate decreases by 5.0, 7.0 and 11.1 percentage points with 1--10, 1--20 and 1--100 ($q < 0.001$).
The corresponding changes in PairAcc are $+0.002$ ($q = 0.78$), $+0.013$ ($q = 0.051$) and $+0.007$ ($q = 0.35$), and 1--100 does not differ from 1--20 ($-0.006$, $q = 0.47$).
\methodtwob{} outperforms every setting by 0.103 to 0.115 ($q < 0.001$).
Confidence intervals and $p$-values come from 5,000 bootstrap resamples of articles, with the Benjamini--Hochberg correction across these 11 comparisons.
All 1--100 scores are integers: 64.0\% are multiples of 10, 79.5\% of 5, and 58.3\% equal 100.

Wider ranges separate some pairs tied by the 1--5 setting.
Among these 4,815 pairs from 192 articles, the 1--10, 1--20 and 1--100 settings still tie 65.7\%, 61.2\% and 50.5\%, with PairAcc of 0.566, 0.578 and 0.582, all above 0.5 ($q < 0.001$).
On the same pairs, DS-ZS and DS-FT reach 0.705 and 0.754.

\section{Implementation Details}
\label{app:training}

\subsection{Fine-Tuning Configuration}
\paragraph{\methodtwob{}.}
We fine-tune d1-2B (\texttt{LiquidAI/d1-2B} on Hugging Face, revision \texttt{652f920}, LFM Open License v1.0) with LoRA (rank 16, $\alpha=32$) for 2,000 steps with a learning rate of $2\times10^{-5}$, 69 warm-up steps and an effective batch of 18 examples.
Each batch holds 9 REALSumm coverage examples and 9 faithfulness examples, which alternate between 5 expert ratings with 4 sentence labels and 4 expert ratings with 5 sentence labels.
The loss is the binary cross-entropy of Equation~\ref{eq:loss} on $P(\mathrm{Yes})$, with the faithfulness and coverage questions of Appendix~\ref{app:prompts}.
Every 100 steps we score an internal validation split of REALSumm (388 summaries, disjoint from the test split) and keep the checkpoint with the highest mean within-article Spearman correlation; checkpoints whose predictions have a standard deviation below 0.05 are not eligible.
This selects step 800.

\paragraph{Qwen3.5-2B.}
The Qwen3.5-2B model that generates scores in Figure~\ref{fig:backbone} is trained with the same data, batches, LoRA rank and schedule, but learns to write the target as an integer from 0 to 100, which we divide by 100.
The Qwen3.5-2B model read as $P(\mathrm{Yes})$ (Appendix~\ref{app:readout}) is trained with the same data, batches and schedule, with the binary cross-entropy of Equation~\ref{eq:loss}.
We use the same checkpoint selection procedure for all fine-tuned models.

\subsection{Evaluation Protocols}
\label{app:protocols}
\begin{table}[t]
\caption{
API scoring failures by evaluation protocol.
}
\label{tab:failures}
\centering
\scriptsize
\setlength{\tabcolsep}{3.2pt}
\renewcommand{\arraystretch}{0.95}
\begin{tabular}{@{}ll rrr@{}}
\toprule
Method & Backbone & Requests & Failed & \begin{tabular}[b]{@{}r@{}}Failure\\rate (\%)\end{tabular} \\
\midrule
\multicolumn{5}{c}{\blk{(a) Prompt-based LLM judges}} \\
G-Eval & GPT-5.6-terra & 8,032 & 142 & 1.77 \\
G-Eval & DeepSeek-V4-Flash & 8,032 & 211 & 2.63 \\
FineSurE & GPT-5.6-terra & 7,498 & 59 & 0.79 \\
FineSurE & DeepSeek-V4-Flash & 7,498 & 300 & 4.00 \\
\midrule
\multicolumn{5}{c}{\blk{(b) Generative models (Section~\ref{sec:analysis:backbone})}} \\
0--100 score & GPT-5.6-terra & 8,875 & 128 & 1.44 \\
0--100 score & DeepSeek-V4-Flash & 8,875 & 55 & 0.62 \\
\midrule
\multicolumn{5}{c}{\blk{(c) \method{} (ours)}} \\
\rowcolor{ourrow} \methodzs{} & d1-ultra & 30,133 & 0 & 0 \\
\rowcolor{ourrow} \methodzs{} & JEV 1.13 & 30,133 & 0 & 0 \\
\bottomrule
\end{tabular}
\end{table}

In Tables~\ref{tab:faith} and~\ref{tab:coverage}, bold and underlined values mark the best and second-best results, and $\pm$ values are half-widths of 95\% bootstrap confidence intervals (Appendix~\ref{app:ci}). Tables~\ref{tab:faith} and~\ref{tab:coverage} omit the baseline backbones: SummaC uses ALBERT-xlarge, AlignScore RoBERTa-base, MiniCheck Flan-T5-Large, UniEval T5-v1.1-Large, and G-Eval and FineSurE GPT-5.6-terra.
On SummEval, PairAcc is computed over the pairs within each article and then averaged over articles; REALSumm PairAcc and Spearman correlation are likewise computed within each article and averaged over articles.
For \methodzs{} coverage, sentence splitting yields 302 source sentences for the ten REALSumm test articles.
All evaluation inputs to \methodtwob{} fit within 8,192 tokens.
TofuEval PairAcc compares summaries within dialogue--topic groups of at least five, using the fraction of supported sentences as gold. \method{} and G-Eval score whole summaries; other evaluators average sentence scores. We weight MediaSum and MeetingBank equally. FRANK PairAcc compares summaries within each article, using the human factuality score as gold; each evaluator's sentence scores are averaged into a summary score. SummHay retains 191 summaries with at least five insights and varying gold scores. Constant predictions contribute zero to Spearman correlation.
In Figure~\ref{fig:backbone}, each fine-tuned model is trained with the objective that matches its scoring method; on REALSumm, zero-shot models use the importance-weighted sentence-level protocol of \methodzs{}, whereas fine-tuned models score whole summaries. For API-based decision models, we keep the question grouping and input format fixed for each evaluation protocol, as evaluating questions jointly or separately may yield different probabilities.

\subsection{Efficiency Measurement}
\label{app:efficiency}
We price every hosted model at its OpenRouter list price: \$0.042 per million input tokens for d1-ultra and JEV~1.13, whose answers are not billed; \$2 per million input and \$12 per million output tokens for GPT-5.6-terra; and \$0.44 and \$1.32 for DeepSeek-V4-Flash. Token counts per request are fitted from the usage of logged calls, and the output tokens of GPT-5.6-terra include its reasoning tokens. Local evaluation time is the median wall-clock time of three full passes after 20 warm-up items on one NVIDIA H200 NVL, excluding model loading, at each evaluator's fastest tested batch size.
The timed region covers each evaluator's full scoring procedure, including sentence splitting, chunking, question generation and score aggregation where applicable; \methodtwob{} needs none of these.
All API scores were collected between November 13 and December 4, 2026, with the model identifiers \texttt{d1-ultra}, \texttt{jev-1.13}, \texttt{gpt-5.6-terra} and \texttt{deepseek-v4-flash}.

\section{Statistical Analysis and API Reliability}
\label{app:stats}

\subsection{Statistical Significance and Confidence Intervals}
\label{app:ci}
We estimate confidence intervals and statistical significance using 5,000 paired bootstrap resamples of source documents, drawn separately for each benchmark and shared across evaluators.
Evaluation metrics and composite scores are recomputed on each resample following Section~\ref{sec:setup:metrics} and Appendix~\ref{app:protocols}, with the score handling described in Section~\ref{sec:setup}.
We estimate one-sided $p$-values from the proportion of resamples in which the performance difference is not positive.
For coverage evaluation, the resampling units are source articles on REALSumm and individual summaries on SummHay.
For the analyses in Appendices~\ref{app:ties} and~\ref{app:scoring_range}, we use two-sided bootstrap tests with the Benjamini--Hochberg correction.
Confidence intervals reflect the variability across the available evaluation units, whose numbers are reported in Table~\ref{tab:data}.
Estimates based on fewer independent source documents should be interpreted with corresponding caution.

Transfer scores in Table~\ref{tab:faith} have 95\% confidence interval half-widths between 0.018 and 0.025, and all three \method{} variants exceed every baseline in Transfer ($p<0.001$).
All three \method{} variants exceed every baseline on FRANK in both sentence-level AUROC and summary-level PairAcc ($p < 0.001$).
On REALSumm, the advantage of \methodtwob{} over the API-based evaluators is not significant.

\subsection{API Scoring Reliability}
\label{app:failures}
Table~\ref{tab:failures} reports the proportion of API requests that do not yield usable scores after retries.
Generative evaluation occasionally encounters content filtering, refusals, or invalid output formats.
A failed FineSurE key-fact extraction affects all candidate summaries of the corresponding article.
To account for scoring reliability, we additionally count pairwise comparisons involving unavailable scores as incorrect when computing PairAcc and AUROC.
Under this protocol, the Overall scores of G-Eval and FineSurE decrease from 0.815 and 0.795 to 0.783 and 0.773, respectively, and reach 0.730 and 0.710 with DeepSeek-V4-Flash.
\methodzs{} is unaffected because both decision model APIs return usable scores for every request.

\section{Evaluation Prompts}
\label{app:prompts}

This appendix lists the prompts used in our experiments. Bracketed italic text marks where an input is inserted.

\subsection{DecisionScore Questions}
For each evaluation, a decision model receives an input with named text fields and an evaluation prompt, and returns $P(\mathrm{Yes})$ through its yes/no probability output.
d1-ultra and JEV~1.13 receive them through their decision APIs, and d1-2B and \methodtwob{} receive the same input and question locally.

\paragraph{Faithfulness.}
Both \methodzs{} and \methodtwob{} use this question for whole summaries; for FRANK sentences and FactCC claims, the sentence or claim fills the summary field.
\promptbox{Question: Evaluate how well the factual claims in the summary align with the evidence in the source. Consider both supported and unsupported claims. Rate the overall degree of factual support.\\[2pt]
State: source = \slot{source document}; summary = \slot{summary}}

\paragraph{Sentence-level faithfulness.}
This question scores the sentence-level training examples of \methodtwob{} and the TofuEval sentences.
\promptbox{Question: Is this summary sentence fully supported by the source document, without contradictions or unsupported factual claims?\\[2pt]
State: source = \slot{source document}; summary = \slot{summary sentence}}

\paragraph{Sentence importance and coverage.}
\methodzs{} asks both questions per source sentence on REALSumm: importance once per document, and coverage once per summary and sentence, with the summary in the source field as evidence.
\promptbox{Importance: Does the candidate sentence contain important information that a summary of the source document should include?\\
State: summarization\_instruction = Summarize the important information in the source.; source = \slot{source document}; candidate\_sentence = \slot{source sentence}\\[2pt]
Coverage: Is the information in this source sentence stated in or clearly entailed by the summary?\\
State: summarization\_instruction = Decide whether the summary contains the information in the source sentence.; source = \slot{summary}; summary = \slot{source sentence}}

\paragraph{Insight coverage.}
Every \method{} variant asks this question for each target insight on SummHay, with the summary as evidence.
\promptbox{Question: Is the information in this insight stated in or clearly entailed by the summary?\\[2pt]
State: summarization\_instruction = Decide whether the summary contains the information in the insight.; source = \slot{summary}; summary = \slot{insight}}

\paragraph{Whole-summary coverage.}
\methodtwob{} and the whole-summary comparisons of Appendix~\ref{app:results} ask this question once per summary.
\promptbox{Question: Evaluate how much of the important information needed to fulfill the summarization instruction is preserved in the summary. Focus on missing relevant information rather than writing quality.\\[2pt]
State: summarization\_instruction = Summarize the important information in the source.; source = \slot{source document}; summary = \slot{summary}}

\subsection{Baseline and Generative Prompts}
\label{app:baseline_prompts}
\paragraph{G-Eval.}
For faithfulness, G-Eval uses its published consistency prompt~\citep{liu-etal-2023-g}:
\promptbox{You will be given a source document. You will then be given one summary.\\
Your task is to rate the summary on one metric.\\
Please make sure you read and understand these instructions carefully. Please keep this document open while reviewing, and refer to it as needed.\\[2pt]
Evaluation Criteria:\\
Consistency (1-5) - the factual alignment between the summary and the source. A consistent summary contains only statements that are entailed by the source document. Penalize summaries that contain hallucinated facts.\\[2pt]
Evaluation Steps:\\
1. Read the source document carefully and identify the facts and details it presents.\\
2. Read the summary and compare it to the source document. Check if the summary contains any factual error that is not supported by the source.\\
3. Assign a score for consistency based on the Evaluation Criteria.\\[2pt]
Source Text:\\
\slot{source document}\\[2pt]
Summary:\\
\slot{summary}\\[2pt]
Evaluation Form (scores ONLY):\\
- Consistency:}
For coverage, the prompt refers to a news article and replaces the criterion and steps with:
\promptbox{Completeness (1-5) - the degree to which the summary includes all key information present in the source document. A complete summary accurately captures the main points, ideas, and relevant details without omitting crucial elements.\\[2pt]
1. Read the news article carefully and identify the main points, key information, and relevant details.\\
2. Read the summary and compare it to the article. Check if the summary captures all essential facts, main ideas, and pertinent details presented in the original article.\\
3. Assign a score for completeness based on the Evaluation Criteria.}
The evaluated GPT-5.6-terra and DeepSeek-V4-Flash API configurations do not provide the token probabilities required for probability-weighted scoring: GPT-5.6-terra rejects such requests, while DeepSeek-V4-Flash returns an empty log-probability list.
We therefore use one generated rating as the evaluation score for each instance in the main comparisons.

\paragraph{FineSurE.}
FineSurE uses its published prompts for fact checking, key-fact extraction and alignment~\citep{song-etal-2024-finesure}, with GPT-5.6-terra in the main experiments.

\paragraph{SummHay.}
On SummHay, every baseline judges whether a summary covers one reference insight. SummaC, AlignScore and MiniCheck take the summary as the premise and the insight as the claim. UniEval asks its consistency question with each insight sentence as the claim and the summary as the document, and averages over insight sentences. QuestEval compares the insight, as the source, with the summary and uses its default score, which averages both directions. G-Eval uses the prompt above with the insight given as a required fact and the criterion ``Completeness (1-5) - the degree to which the summary includes the required fact. A complete summary states that fact or clearly entails it.'' FineSurE skips key-fact extraction and applies its key-fact alignment prompt with the insight as the only key fact, scoring Yes as 1 and No as 0.

\paragraph{Generated scores.}
The generative models of Section~\ref{sec:analysis:backbone} receive the \method{} question followed by the inputs, each on its own line after a label (\texttt{Source:}, \texttt{Summary:}, \texttt{Summary sentence:}, \texttt{Candidate sentence:} or \texttt{Source sentence:}; the whole-summary coverage and sentence importance questions also include \texttt{Summarization instruction:}), and end with:
\promptbox{Give only the probability that the answer is Yes, as an integer from 0 to 100. 0 means certainly No and 100 means certainly Yes. Use the full range; do not round to the nearest 10.}
To read $P(\mathrm{Yes})$ from Qwen3.5-2B (Appendix~\ref{app:readout}), we drop this ending, append ``Answer Yes or No.'' to the question, and disable thinking.

\subsection{Question Variants}
\label{app:prompt_variants}
The paraphrases of Appendix~\ref{app:robust}, written before scoring, are:
\promptbox{Faithfulness 1: Determine to what degree the factual claims in the summary are supported by the source. Consider claims the source supports as well as claims it does not. Rate the overall factual support.\\[2pt]
Faithfulness 2: Examine how consistent the summary's factual content is with the evidence in the source. Consider supported and unsupported claims alike. Rate the overall extent of factual support.\\[2pt]
Insight coverage 1: Does the summary contain the information in this insight, either explicitly or by clear entailment?\\[2pt]
Insight coverage 2: Can the information in this insight be found in the summary, stated directly or clearly entailed?}

\end{document}